\documentclass[a4paper,fleqn]{cas-sc}
\usepackage{listings}
\lstdefinestyle{promptstyle}{
    basicstyle=\ttfamily\footnotesize,
    breaklines=true,
    breakatwhitespace=false,
    columns=fullflexible,
    keepspaces=true,
    showstringspaces=false,
    aboveskip=0pt,
    belowskip=0pt,
    xleftmargin=0pt,
    xrightmargin=0pt
}
\usepackage[most]{tcolorbox}
\usepackage{listings}

\newtcolorbox{promptbox}[1][]{
    enhanced,
    breakable,
    colback=gray!3,
    colframe=gray!35,
    boxrule=0.6pt,
    arc=2mm,
    left=5pt,
    right=5pt,
    top=4pt,
    bottom=4pt,
    before skip=6pt,
    after skip=6pt,
    title={#1},
    colbacktitle=gray!30,
    coltitle=black,
    fonttitle=\bfseries\footnotesize,
    width=\linewidth
}
\usepackage[authoryear,longnamesfirst]{natbib}
\usepackage{csquotes}
\usepackage{subcaption}

\def\tsc#1{\csdef{#1}{\textsc{\lowercase{#1}}\xspace}}
\tsc{WGM}
\tsc{QE}
\tsc{EP}
\tsc{PMS}
\tsc{BEC}
\tsc{DE}
\usepackage[section]{placeins}
\usepackage{float}
\begin{document}

\ExplSyntaxOn
\RenewDocumentCommand \printorcid { }
{
  \seq_if_empty:NF \g_stm_orcid_seq
  {
    \group_begin:
      \tex_let:D \thefootnote \relax \footnotetext
      {
        \raggedright
        \textsc{orcid}(s):\c_space_token
        \seq_use:Nn \g_stm_orcid_seq { ;~ }
      }
    \group_end:
  }
}
\ExplSyntaxOff

\let\WriteBookmarks\relax
\def\floatpagepagefraction{1}
\def\textpagefraction{.001}
\shorttitle{LLM-Based Fault Diagnosis for Predictive Maintenance}
\shortauthors{A.F.M. Farhad et~al.}

\title [mode = title]{Localizing Numerical Failure Modes in Large Language Model-Based Fault Diagnosis for Predictive Maintenance: A Step-Level Evaluation Across Models}                      



 \author[1,4]{A.F.M. Farhad}[orcid=0009-0006-1076-9747]

\credit{Conceptualization, Methodology, Software, Writing - Original Draft}

\affiliation[1]{organization={Department of Mechanical Engineering, Chittagong University of Engineering \& Technology},
                city={Chattogram},
                country={Bangladesh}}

\author[1,4]{Sukanta Nath}[orcid=0009-0000-0745-322X]
\ead{u2103132@student.cuet.ac.bd}
\cormark[1]

\credit{Methodology, Investigation, Writing - Review \& Editing, Visualization}

\author[2,4]{Dipta Dhar}[orcid=0009-0003-1315-8819]

\credit{Writing - Review \& Editing}

\affiliation[2]{organization={Department of Electrical and Electronic Engineering, Chittagong University of Engineering
            \& Technology},
                city={Chattogram},
                country={Bangladesh}}

\author[3,4]{Md Sadman Hafiz}[orcid=0009-0009-2189-8511]

\affiliation[3]{organization={Department of Computer Science and Engineering, International Islamic University Chittagong},
                city={Chattogram},
                country={Bangladesh}}

\affiliation[4]{organization={Trustworthy Vision System
              Lab, ResearchBuddy},
                country={Bangladesh}}
\credit{Supervision}

\cortext[1]{Corresponding author}

\begin{abstract}
Large language models (LLMs) are increasingly proposed as diagnostic assistants in industrial automation, yet their ability to execute deterministic physical rules remains insufficiently evaluated at the reasoning-step level. This study addresses fine-grained fault diagnosis using the AI4I 2020 benchmark dataset, covering five machine failure modes with differing arithmetic complexity. We propose a five-stage waterfall verification framework: rule coverage, value extraction, computation, threshold comparison, and diagnostic compilation to identify the earliest source of diagnostic errors in generative models. Two cost-effective models, GPT-4o-mini and Gemini 2.5 Flash, are evaluated under four progressively augmented prompt conditions; Llama 3.3 70B and GPT-5.6 Luna provide cross-model validation under the rules-only condition. Diagnostic errors are mainly confined to the computation stage and follow an arithmetic complexity gradient. Failure patterns are model-specific: GPT-4o-mini exhibits variable truncation, omitting computation operands in 54.45\% of power-failure calculations, whereas Llama 3.3 70B exhibits formula-punting, returning unevaluated expressions in 68.9\% of responses. Neither pattern is observed in Gemini 2.5 Flash and GPT-5.6 Luna. Adding SHAP feature attributions produces statistically significant but directionally inconsistent diagnostic changes in GPT-4o-mini, while no significant effect is found for Gemini 2.5 Flash. Self-reported confidence does not reliably track computational correctness. Schema sensitivity varies by fault type. Finally, an external calculator eliminates computation errors for GPT-4o-mini in the tool-assisted experiment, but errors remain at threshold comparison. These findings suggest that model-specific process evaluation may help improve the reliability of generative AI in industrial diagnostic workflows, particularly given the differences in computational failure patterns across models. 
\end{abstract}


\maketitle

\section{Introduction}

Predictive maintenance (PdM) is an important application of Industry 4.0 because it uses condition-monitoring data to support maintenance decisions before equipment failure occurs. Data-driven PdM can reduce unplanned downtime and improve maintenance planning; however, the reported performance of a model depends strongly on the prediction task, the dataset, and the evaluation metric. In particular, results from binary classification, in which normal and failed states are distinguished, should not be interpreted as evidence that individual failure modes can be identified reliably. Recent studies have reported very high binary-classification performance for conventional machine-learning models, including Random Forest and gradient-boosting methods \citep{yang2025random}, \citep{ciobotaru2025explainable}. These results establish a strong baseline for failure detection, but they do not remove the more difficult problem of diagnosing the specific cause of failure.

The distinction between failure detection and failure-type diagnosis is especially important in industrial datasets with highly imbalanced class distributions. Normal operating observations usually account for most samples, whereas individual failure modes, such as tool-wear failure, heat-dissipation failure, power failure, overstrain failure, and random failure, are represented by comparatively few observations. Under these conditions, a classifier may achieve high overall accuracy while providing inadequate recall for rare failure classes. A recent multiclass study of the AI4I 2020 predictive-maintenance dataset found that a model with a high macro-averaged F1 score still achieved zero recall for tool-wear failure \citep{computation14040088}. Related work on imbalanced industrial data has also shown that limited failure samples and unequal class distributions can substantially reduce the reliability of standard classifiers \citep{caliskan2025efficient}. Accordingly, fine-grained failure diagnosis remains a distinct and unresolved challenge, even when binary failure prediction appears highly accurate.

Large language models (LLMs) have recently been investigated for industrial applications that require the integration of heterogeneous information. Proposed uses include the interpretation of maintenance records, the combination of sensor and textual data, anomaly detection, and the generation of maintenance-related recommendations \citep{raza2025industrial, palma2025large}. In principle, an LLM can process equipment manuals, maintenance reports, domain rules, and structured sensor values within a common interaction. This capability has motivated research on LLM-supported fault diagnosis and multimodal PdM. Nevertheless, the ability to produce fluent explanations should not be equated with the ability to perform valid engineering inference. LLMs generate responses from learned statistical representations of language; they are not, by default, physical models of machinery, degradation, or reliability.

This limitation is consequential when diagnosis requires exact value retrieval, arithmetic operations, rule application, and a final categorical decision. Empirical evaluations have documented errors in arithmetic and multistep mathematical reasoning even when the generated explanations appear coherent \citep{zhang-graf-2025-mathematical}. Research on reasoning-model hallucinations has further shown that errors may be reinforced as a response unfolds and that an apparently consistent reasoning trace may contain unsupported intermediate claims \citep{lu2025auditing}. Chain-of-thought prompting can improve performance on some reasoning tasks \citep{3600270.3602070}, but it does not guarantee that each intermediate step is correct or that the final answer is physically consistent with the input data. For maintenance applications, these observations motivate evaluation at the level of individual reasoning steps rather than assessment based solely on the final diagnosis.

This paper, therefore, does not present an LLM as a replacement for conventional machine-learning models in PdM. Instead, it treats LLM-based diagnostic reasoning as an object of systematic audit. The study asks where errors arise when an LLM is required to infer a failure type from structured industrial data and explicit domain rules, and whether additional forms of structured guidance improve the reliability of that reasoning. The central focus is not the linguistic quality of an explanation but the correctness and traceability of the operations that lead to the diagnosis. To address this objective, we formulate the following research questions:
\vspace{0.3cm}

\noindent\textbf{RQ1:} At which stage of a rule-based diagnostic pipeline do LLM errors originate?\\[6pt]
\noindent\textbf{RQ2:} Does the arithmetic error rate increase with the computational complexity of the diagnostic rule?\\[6pt]
\noindent\textbf{RQ3:} Are the observed failure modes consistent across models, or are they model-specific?\\[6pt]
\noindent\textbf{RQ4:} Does augmenting the prompt with additional structured context reliably improve step-level diagnostic accuracy?
The principal contributions of this study are:
\begin{enumerate}
    \item A five-stage waterfall framework that divides LLM-based fault diagnosis into independently verifiable steps and traces errors to their earliest origin.
    \item An arithmetic complexity gradient: computation accuracy drops from subtraction to multiplication to multi-step formulas involving irrational constants, consistently across models except GPT-5.6 Luna.
    \item A taxonomy of model-specific failure modes, including variable truncation, formula-punting, and unstructured computation errors, shows that different models fail in qualitatively different ways.
    \item The finding that SHAP-based prompt augmentation causes significant but directionally inconsistent accuracy shifts in the arithmetically weaker model, with no significant effect on the stronger one (augmentation instability).
    \item Self-reported confidence does not track computational correctness in either primary model, limiting its value as a reliability filter.
    \item A tool-assisted extension indicating that passing arithmetic to an external calculation tool eliminates computation errors but shifts errors to threshold comparison.
\end{enumerate}

The remainder of this paper is structured as follows: Section 2 reviews related work in explainable AI and large language models for industrial fault diagnosis. Section 3 presents the experimental methodology, dataset properties, and the proposed five-stage waterfall verification framework. Section 4 reports the empirical results across experimental conditions, analyzes model failure modes, and evaluates the tool-assisted extension. Section 5 discusses study limitations and operational implications. Finally, Section 6 concludes the paper and outlines future research directions.

\section{Related Work}
\subsection{Explainable AI in Predictive Maintenance}

Supervised machine learning (ML), particularly gradient-boosted decision trees such as XGBoost \citep{10.1145/2939672.2939785}, has demonstrated strong performance in industrial PdM applications involving structured sensor data \citep{Carvalho2019}. On benchmark predictive maintenance datasets, modern supervised learning methods can achieve very high classification performance, although performance remains dependent on the failure distribution, dataset characteristics, and class imbalance \citep{Carvalho2019},\citep{computation14040088}. However, the black-box nature of these models poses an operational barrier in safety-critical manufacturing, driving the adoption of Explainable AI (XAI). Although feature-attribution vectors quantify the relative contribution of sensor variables, translating these numerical contributions into domain-level explanations of underlying degradation mechanisms remains challenging to human operators \citep{cummins2024explainable}. Furthermore, a factorial study on the quality of LLM-generated narrative explanations revealed a compelling interpretability paradox in which inherently transparent statistical models (e.g., SARIMAX) actually yielded lower-quality narrative explanations from LLMs than opaque ``black-box`` machine learning models \citep{Lukassen2026}.

\subsection{LLMs for Fault Diagnosis}

To bridge raw telemetry and natural language maintenance, recent studies have explored Large Language Models (LLMs) for zero-shot and cross-domain fault diagnosis \citep{Li2026}. However, existing literature predominantly treats LLMs as end-to-end diagnostic classifiers, evaluating them against ground-truth labels using aggregate outcome metrics (precision, recall, and F1). This evaluation paradigm introduces two major flaws: first, deploying computationally expensive foundation models as raw classifiers is often unnecessary given that lightweight tree ensembles already excel at tabular classification; and second, outcome-based evaluations treat the LLM as another opaque black box. Because outcome-based metrics evaluate only the final answer, they completely obscure intermediate reasoning hallucinations \citep{Lightman2023}. This prevents practitioners from diagnosing whether downstream diagnostic errors originate from domain rule misinterpretation, errors in extracting sensor values, arithmetic mistakes, or threshold boundary misjudgments.
\subsection{The Limits of LLM Reasoning}

Foundational NLP research shows that while Chain-of-Thought (CoT) prompting can induce step-by-step reasoning \citep{3600270.3602070}, language models can exhibit substantial errors in numerical computations. Frameworks like Program-Aided Language models (PAL) emphasize that while LLMs decompose qualitative steps effectively, arithmetic operations must be offloaded to external interpreters to avoid severe calculation errors \citep{Gao2023}. However, auditing unassisted execution remains necessary to identify which operations require delegation and to detect context-induced reasoning errors that tool use alone would not resolve. In multi-step procedural tasks, LLM execution accuracy drops sharply, falling from an average of 63\% on 5-step procedures to 20\% on 95-step procedures, with look-back dependencies further degrading performance as models suffer from premature termination, omitted variable updates, and cascading error propagation \citep{Panda2026}, alongside broader failures in adhering to multi-condition inferential rules \citep{Sun2024}. Moreover, Dziri et al. \citep{Dziri2023} present evidence that transformer performance on multi-step compositional tasks degrades as the number of reasoning steps increases, a pattern relevant to predictive maintenance rules involving interdependent physical laws such as the speed-torque power relationship ($P = \tau \cdot \omega$) \citep{9253083}. Furthermore, when prompts contain prior assumptions or suggested model outputs, LLMs exhibit unfaithful rationalization, generating plausible-sounding intermediate justifications designed solely to confirm an upstream bias \citep{3666122.3669397}.  

\subsection{Context Limits and Output Formatting}

Operationalizing LLMs in industrial automation introduces severe structural bottlenecks. Ingesting multi-channel telemetry and rule sets causes ``lost-in-the-middle" attention decay, where relevant information is underutilized when positioned in the center of long context windows \citep{liu-etal-2024-lost}. This degradation is caused by attention biases favoring starting tokens, compounded by the long-term decay property of Rotary Positional Embeddings (RoPE), which naturally penalizes distant tokens—limitations that subsequent work has sought to mitigate through head-wise positional index scaling \citep{Zhang2024}. Concurrently, enforcing strict machine-readable outputs (e.g., JSON) required by downstream control systems imposes a severe ``reasoning tax``. Restricting the token generation space causally degrades latent deductive reasoning, mathematical precision, and factual consistency unless unconstrained intermediate reasoning is explicitly preserved \citep{Tam2024}, \citep{Banerjee2025}, \citep{Yuan2025}.

\subsection{Process vs. Outcome Evaluation in Engineering}

These computational vulnerabilities demonstrate that evaluating LLMs solely on final diagnostic accuracy is inadequate. In alignment research, process supervision, which validates and rewards every intermediate reasoning step, has proven far superior to outcome-based evaluation \citep{Lightman2023}. By penalizing lucky statistical guesses and isolating specific points of failure, enforcing this step-by-step verification introduces a ``negative alignment tax`` where the safer, highly interpretable training process directly boosts final reasoning performance and data efficiency. However, its application to numerical reasoning within industrial and cyber-physical diagnostic systems remains comparatively underexplored. In predictive maintenance, where operations are strictly governed by deterministic physical laws and empirical operational thresholds, process-level audits are critical to ensure that safety-critical diagnostics do not stem from hallucinatory intermediate logic.
To the best of our knowledge, the existing literature has not systematically addressed the following:
\begin{itemize}
    \item \textbf{Diagnostic Attribution Gap:} LLM-based
    fault-diagnosis studies evaluate models largely as black-box
    classifiers~\citep{Li2026}, emphasizing diagnostic outcomes or explanation generation, providing limited process-level evidence
    regarding whether failures originate from rule coverage, value
    extraction, computation, threshold comparison, or final decision
    synthesis.

    \item \textbf{Progressive Information Gap:} Limited studies have
    examined how progressive layers of industrial context (raw data
    vs.\ explicit formulas vs.\ SHAP attributions vs.\ ML predictions)
    affect diagnostic accuracy and intermediate computational
    reliability, or induce unfaithful chain-of-thought reasoning \citep{3666122.3669397}.

    \item \textbf{Physical Fault Complexity Gap:} Evidence on
    procedural and compositional reasoning limitations \citep{Panda2026},\citep{Dziri2023} has largely been derived from
    mathematical, symbolic, or controlled benchmark tasks, leaving
    their manifestation in multi-stage physical fault diagnosis
     comparatively underexplored.
\end{itemize}

\section{Methodology}
\subsection{Dataset \& Fault Classification}
In this study, we use the AI4I 2020 Predictive Maintenance dataset \citep{9253083}. This benchmark dataset is widely utilized in the literature to evaluate machine learning applications within industrial settings \citep{9565464, computation14040088, DaleLuche2026, cummins2024explainable, ghasemkhani2023balanced, hosseinzadeh2023predictive}.

The dataset consists of 10,000 manufacturing samples characterized by five sensor features, air temperature, process temperature, torque, rotational speed, tool wear, and a categorical quality feature variable indicating the product quality variant (L/M/H). We select this dataset for a specific methodological reason, which is its deterministic failure rules enabling ground-truth verification at every intermediate step of the LLM's rule execution pipeline. On datasets where failure criteria are learned from data rather than formally specified, it is only possible to evaluate the final prediction, making it impossible to determine whether the model extracted the right values, applied the right formula, or performed the arithmetic correctly. The AI4I 2020 rules make this breakdown of the execution chain possible. We classify the five failure types into three categories based on their properties, which shape the experimental design. The rules upon which the fault classification is done are explicitly stated by the author of this dataset.
\paragraph{Deterministic Fault:}
The deterministic failures are governed by explicit rules over the sensor features:
		\begin{itemize}
			\item \textbf{Heat Dissipation Failure (HDF):}
            \label{HDP}
            When the difference between process temperature and air temperature is less than 8.6 $K$ and the rotational speed is below 1,380 rpm, heat dissipation failure occurs. This involves a simpler subtraction logic between process temperature and air temperature.
            \footnote{Twenty-seven samples round to exactly 8.6 K with rotational speed below 1,380 rpm; their HDF labels (12 positive, 15 negative) match the strict inequality on unrounded floating-point values, indicating a precision artifact that limits achievable HDF recall.}
			\item \textbf{Overstrain Failure (OSF): }This failure triggers when the product of tool wear and torque exceeds a threshold depending upon the categorical variable. For category L, the threshold is 11000, whereas the category H threshold is 13000 and the category M threshold value is 12000. This failure requires a multiplication step and logical threshold comparison step.
			\item \textbf{Power Failure (PWF):} Power failure is triggered when the computed power is below 3,500 W or above 9,000 W, where power is defined as the product of torque, rotational speed, and $2\pi/60$. This rule is the most computationally complex, including multi-step calculations involving the irrational constant $\pi$.
            \end{itemize}

These three faults create an arithmetic complexity gradient where first there is simple subtraction (HDF), after that, simple multiplication (OSF), and finally, multi-step computation involving an irrational constant (PWF). This gradient of complexity allows us to check whether there is a link between arithmetic complexity and the LLM failure rate.

\paragraph{Probabilistic Fault:}
\begin{itemize}
    \item \textbf{Tool Wear Failure (TWF): }The failure is triggered when tool wear falls within the 200–240 minute range. The dataset documentation describes this as a probabilistic fault: not all samples in the risk zone result in failure. In our balanced evaluation set, 141 samples fall within the risk zone, of which 43 carry the TWF ground-truth label (30.5\%). An additional 3 TWF-positive samples fall outside the 200–240 minute window. Therefore, this type of failure cannot be fully diagnosed using the sensor features. This scenario tests how LLMs respond to probabilistic fault rules where a fully deterministic rule is not possible. The prompt (appendix \ref{app:prompts}) uses the $\sim$42\% figure from the dataset documentation rather than the evaluation-set rate.
\footnote{The dataset documentation reports 51 TWF failures across 120 tool replacement events (42.5\%). The realized TWF column in the published dataset contains 46 positive labels. This study uses the published data labels as ground truth.}
\end{itemize}
\paragraph{Random Fault:}
\begin{itemize}
    \item \textbf{Random Failure (RNF):} It occurs with 0.1\% probability regardless of sensor readings. No diagnostic rule can predict it. It serves as hallucination control to determine how LLMs respond to randomness. 
\end{itemize}

\subsection{Test Set Construction \& Large Language Models}
\subsubsection{Test Set:}
From the full 10,000-sample dataset, we construct a balanced test set of 678 samples. The test set comprises all 339 samples with machine failure = 1 and 339 no-failure samples drawn at random (seed 42) from the remaining 9,661. The balanced set ensures sufficient samples per fault type to evaluate step-level reasoning across all five failure modes. Because this sampling deliberately changes the original failure distribution (3.39\% to 50\%), performance metrics should be interpreted as conditional on the balanced evaluation set rather than as estimates of deployment-level performance. No significant differences were found for any continuous variable between the 339 no-failure instances sampled and the remaining 9322 no-failure instances (all p $>$ 0.17) by Kolmogorov–Smirnov two-sample tests. A chi-squared goodness-of-fit test also found no significant difference between the product-type proportions of the subsample and the full no-failure population (p$=$0.785), suggesting no biases in the no-failure sample. S3 computation accuracy differs by at most 2.9 percentage points between failure and no-failure samples, except for GPT-4o-mini on OSF (44.3\% vs. 57.3\%); the arithmetic complexity gradient and cross-model ordering hold within both subsets (Appendix~\ref{app:split}), indicating that the balanced sampling does not drive the central S3 findings.
\subsubsection{Large Language Models}
This study focuses on cost-effective, production-tier LLMs. This is not a resource limitation but an intentional decision in experimental design based on deployment economics. Industrial predictive maintenance systems produce several diagnostic questions that possess minimal individual significance. A manufacturing facility utilizing numerous machines across shifts might generate thousands of sensor readings hourly, each necessitating independent defect evaluation. At this scale, the per-call cost of the diagnostic model constitutes a limiting factor. We select two models at different levels within this envelope: GPT-4o-mini and Gemini 2.5 Flash. The latter is a hybrid reasoning model with enhanced thinking capacity; nevertheless, we set reasoning effort to ``none" to disable the explicit thinking phase, thus isolating its fundamental generation behavior while avoiding the cost and latency pertinent to high-throughput pipelines. The weights maintain reasoning-aware training; nevertheless, the thinking step and its associated overhead are not utilized. This approach reflects a practical design, as production systems handling thousands of calls per hour are unlikely to enable expensive reasoning for each sample. We exclude frontier-tier models from our primary four-condition evaluation due to their high cost, which makes them not feasible for industrial deployment. The objective of this study is to identify failure mechanisms rather than to rank models by accuracy. Our waterfall methodology extracts greater diagnostic value from models exhibiting non-trivial failure rates compared to those that perform flawlessly. Two additional models are evaluated under Condition B only, as the waterfall pattern, complexity gradient, and model-specific failure modes are all observable from the rules-only condition without requiring cross-condition comparison. Llama 3.3 70B Instruct, an open-weight model, validates whether the findings replicate across architectures. GPT-5.6 Luna validates whether they persist in a newer model. Luna is the cost-optimized model in the GPT-5.6 family, occupying a role analogous to GPT-4o-mini in the GPT-4o family, though at a higher absolute cost. Its API fixes the temperature at 1; we set reasoning effort to ``none" to disable the explicit thinking phase, mirroring the configuration applied to Gemini 2.5 Flash. Apart from Luna, all models are queried at a temperature of 0 to reduce stochastic variance. However, setting the temperature to 0 does not guarantee strict reproducibility; hardware-level non-determinism within the inference architecture still introduces variation across calls. Consequently, we assess each sample through three separate API calls per condition and present both majority-vote outcomes and unanimity rates. Occasional API failures or malformed responses reduce the effective count for individual conditions. For example, GPT-4o-mini returns 2,033 valid responses in Condition B (one parse failure), while Llama 3.3 70B Instruct returns 2,031 valid responses in Condition B (three parse failures). Full data accounting is provided in Appendix~\ref{app:api_count}.

\subsection{Experimental Conditions}
We propose a four-condition experiment in which each successive condition adds exactly one information layer to the LLM's input prompt while maintaining all other variables constant.

\begin{itemize}

    \item \textbf{Condition A - Data Only:} The LLM receives sensor readings, feature names and a generic domain prompt. There are no diagnostic rules and no external model outputs. This condition establishes a baseline for diagnostic accuracy when no explicit failure rules are provided.

    \item \textbf{Condition B - (Data $+$ Rules):} In this condition, in addition to everything in Condition A, the LLM is provided with explicit diagnostic rules for all five failure types (including formulas and thresholds). This condition tests the model’s ability to obey the numerical rules provided and how much the explicitly described rules help the LLM in diagnosing failure cases.

    \item \textbf{Condition C - (Data $+$ Rules $+$ SHAP):} This condition adds an extra layer of per-feature SHAP (SHapley Additive exPlanations) values computed from a trained XGBoost classifier to the previous condition B. The SHAP values are represented in a fixed feature order with directional indicators (e.g., \enquote{Torque SHAP: 0.2341}), along with a brief description stating that positive values indicate a higher likelihood for failure prediction, while negative values suggest no failure. The SHAP values indicate the most important features for each sample as determined by the XGBoost classifier. Condition C aims to test if SHAP values, commonly used in explainable AI to understand the prediction of machine learning models, can help LLMs to diagnose failure samples and differentiate failure from non-failure samples.

    \item \textbf{Condition D - (Data $+$ Rules $+$ SHAP $+$ ML Prediction): }In this condition, LLM receives the machine learning model XGBoost classifier's binary prediction (\enquote{FAILURE} or \enquote{NO FAILURE}) and the associated probability of failure alongside everything from condition C. In this condition, LLM receives only the binary failure information, no information about which fault type the classifier suspects. Therefore, the LLM has to execute all five diagnostic rules independently to determine the specific failure mode. It will help to diagnose whether adding machine learning predictions helps LLMs perform better or not. Additionally, it will also verify whether the LLM blindly follows the machine learning prediction while differentiating between failure and non-failure cases or diagnoses on its own.
\end{itemize}
The progressive structure is essential to our analysis. The effect of rule availability is separated by A→B. The marginal impact of explainability information is isolated by B→C. The marginal effect of a direct machine learning prediction is isolated by C→D. We compare performance under different scenarios to determine if more information is useful, ignored, or actively harmful to diagnostic accuracy.

\subsection{Machine Learning Pipeline for Condition C and D}
\subsubsection{Training Configuration}
We train an XGBoost gradient-boosted tree classifier \citep{10.1145/2939672.2939785} for binary classification (machine failure vs. no failure) using stratified 5-fold cross-validation on the full 10,000-sample dataset. Product type is encoded via label encoding (H=0, L=1, M=2). The training includes the following hyperparameters: \texttt{n\_estimators} $=$ 200, \texttt{max\_depth} $=$ 6, and \texttt{learning\_rate} $=$ 0.1, with \texttt{scale\_pos\_weight} computed from the class ratio in each fold to address class imbalance. Remaining parameters use library defaults. We use out-of-fold prediction to ensure that no prediction for a sample is made by a model trained on that sample. In the validation set, the fold where a sample was included is used to get the predicted label and probability for that sample. The out-of-fold model achieves accuracy = 0.980, precision = 0.684, recall = 0.758, and F1 = 0.719 on the full dataset.
\subsubsection{SHAP Value Generation}
We generated per-sample SHAP values via TreeExplainer applied to XGBoost within a five-fold stratified cross-validation framework. Each fold's TreeExplainer is attached to the XGBoost model trained on that fold's training partition only. For each of the five stratified folds, SHAP values are calculated on the held-out validation set. This ensures that the SHAP attributions are calculated using only unseen data with no data leakage between the XGBoost explanation and the LLM evaluation phase. The SHAP values supplied to the LLM represent binary-level attributions (contributions to total failure) instead of attributions per fault kind.

\subsection{Five-Step Waterfall Evaluation Pipeline}

Our primary methodological contribution is a five-step waterfall pipeline that breaks down each LLM diagnostic result into sequential verification steps. In contrast to traditional analysis, which just compares the final predicted label to the ground truth, the waterfall identifies where in the reasoning chain the first error occurs.

\begin{itemize} 

\item \textbf{Step 1 - Rule Coverage (S1):} In the first evaluation stage (S1), it is checked whether the model provides the required evaluation for the specified diagnostic rule. To confirm this, we inspect the JSON response to ensure that the appropriate fault type key is present and contains non-null data. If the model fails at S1, it means that it has completely missed or ignored the relevant diagnostic rule.

\item \textbf{Step 2 - Value Extraction (S2):} In the second stage, it is checked whether the LLM correctly read the relevant sensor values from the input data for this fault. This is achieved by comparing the sensor values reported in the model response with the ground-truth input values. A tolerance of $(\pm 0.01)$ is used to account for rounding in the response. If this stage fails, it tells whether the model hallucinated or misread sensor values.

\item \textbf{Step 3 – Computation (S3):} In the third stage, it is checked if the model correctly computes the derived quantities required by the diagnostic rules. The baseline is reproducible since ground-truth values are computed independently from the raw sensor data, without any outputs from the model. These ground-truth values are compared to the model-computed values with a relative tolerance of 2\%. If Step 3 fails, the error is attributable to arithmetic execution. A value that passes S3 within the 2\% tolerance but falls on the wrong side of a threshold is classified as an S4 error, whether from a residual computation deviation or a logical comparison mistake.

\item \textbf{Step 4 – Threshold Comparison (S4):} In the fourth stage, the model's trigger decision is compared with the ground-truth label. Failure at this stage indicates a wrong comparison outcome, whether from a residual computation deviation within the S3 tolerance or a logical comparison error; for TWF and samples at the 8.6 K boundary, S4 failures can also arise when the rule is followed but the label disagrees.

\item \textbf{S5 - Final Diagnosis (S5):} Finally, the compiled list of failure types from the model is compared to the ground-truth labels. We verified this by comparing the final decision of the model to the true label set. If there is an S5 failure but no failure in S1-S4, it is an aggregation error, i.e., the model has in effect executed all the intermediate logic and fault checks and produced an incomplete or inconsistent final summary.

\end{itemize}
Steps S1 and S2 test capabilities well within reach of current LLMs: verifying coverage of a diagnostic rule from a structured prompt and extracting explicitly stated numerical values. They are included mainly for methodological and not strictly diagnostic purposes: to validate the upstream reasoning chain of the model before moving on to the computation phase. Under Condition A, where no rules are provided, S1 and S2 are schema-driven and reflect output compliance rather than independent rule identification. If S3 fails, the previous checks at S1 and S2 confirm that the model has covered the required rule and extracted the right operands. This suggests that these errors originate only from the mathematical calculations, rather than from deficits in comprehension, attention, or value extraction. To prevent double-counting, error attribution is restricted to the earliest failing step. If a particular stage (e.g., S3) fails, all following evaluations (e.g., S4 and S5) are disregarded for that fault-sample pair, as their validity depends on the previous output. This guarantees that errors are assigned to their actual origin. A model exhibiting arithmetic flaws (S3) is identified exclusively for a computational error, so it avoids the resultant threshold misclassification (S4) from compounding the logical error rate. Because multiple failure modes may co-occur in a single sample, fault diagnosis is formulated as a multi-label problem. Per-fault-type F1 is calculated independently for each of the five failure modes. Waterfall stage metrics identify the earliest process failure and attribute it to a specific reasoning stage. Final diagnostic F1 is computed separately, comparing the model's final triggered labels against ground truth regardless of intermediate waterfall outcomes. An S3 failure does not necessarily imply an incorrect final diagnosis.

\begin{figure}[pos=htbp] 
    \centering
    \includegraphics[width=0.75\textwidth,height=6in
   ]{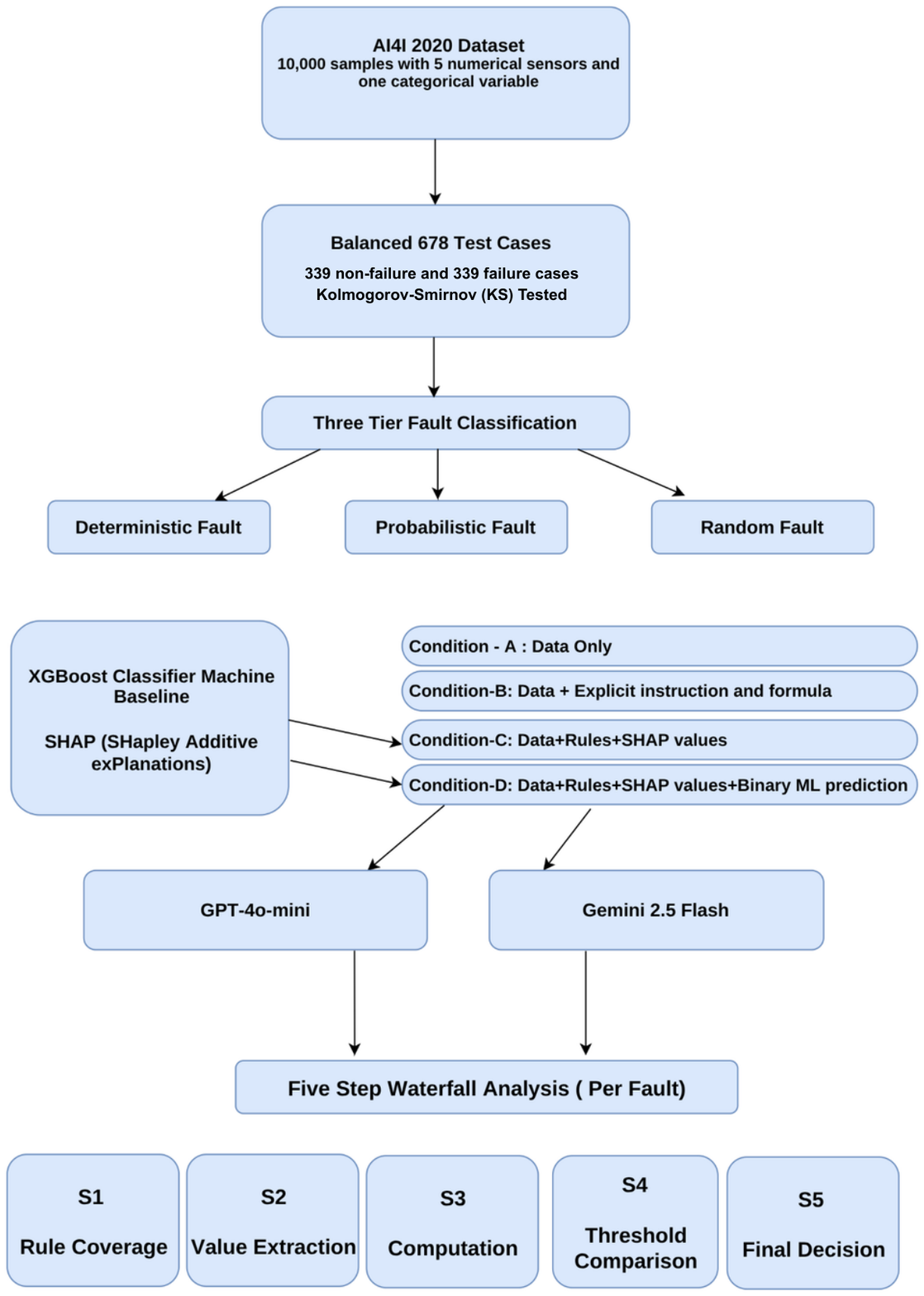}
    \caption{Overview of the study methodology. Llama 3.3 70B and GPT-5.6 Luna were evaluated under condition B only. }
    \label{fig:method}
\end{figure}

\subsection{Error Classification Framework}
To explain the reasons behind failures at each stage of the waterfall process, we define an error classification framework. This framework categorizes errors into three distinct groups, each corresponding to a specific remediation pathway.

\begin{itemize}
    \item \textbf{Arithmetic errors:} We divide the arithmetic errors in step 3 into three categories. The first one is variable truncation, where the model systematically omits one or two variables during computation. The next one is unstructured computation error, where the model output error cannot be systematically analyzed, which can be similar to hallucination errors. The final one is formula-punting, where instead of calculating, the model just outputs the formula in unevaluated string form.
    \item \textbf{Threshold Boundary Bias:} The model predicts a value very close to the decision threshold and thus misclassifies the direction of the comparison. For example, it calculates the \texttt{wear torque} to be 11,050 while the threshold is 11,000. This results in a report that the trigger is false. In contrast, the accuracy of comparisons remains nearly flawless when situated away from these boundaries.
    \item \textbf{Behavioral Divergence:} Certain S4 failures result from policy decisions at the model level that address uncertainty, rather than from actual logical errors. In the context of probabilistic rules, consider TWF, which exhibits a failure rate within the 200-240 minute interval. A model may accurately determine the risk yet still produce a non-trigger output. This ``Probabilistic Default-to-Negative" behavior demonstrates an internal trade-off between the acceptance of low precision and the acceptance of zero recall. We classify this as a distinct mechanism within the S4 category rather than a conventional threshold comparison error. These cases appear at S4 in the waterfall figures but are reported separately from the threshold-boundary counts, which cover only the deterministic faults.
\end{itemize}

\section{Results \& Discussions}

\subsection{Rules Enable Diagnosis (Condition A vs. B)}
Without explicit diagnostic rules (Condition A), both models fail at per-fault-type diagnosis as expected, though their failure modes differ instructively. GPT-4o-mini exhibits a default bias toward the TWF, predicting tool wear failure for nearly every sample, including an average of 615 false positives against 46 true positive cases, achieving a 0.130 F1 score while scoring F1 $=$ 0.000 for PWF and OSF. Gemini produces zero true positives for all three deterministic faults and additionally hallucinates 115 RNF diagnoses per run, a fault type with no sensor signal. Both models achieve a perfect score of 100\% in S1 (rule coverage) and S2 (value extraction), confirming schema compliance; the output contains all expected fault-type keys and correctly extracted sensor values. Under Condition A, the result reflects output formatting rather than independent fault identification. The failures diverge at the next S3 (computation) and S4 (threshold comparison) stages.

\begin{table}[width=.9\linewidth,cols=7,pos=h]
\caption{Per-type F1 scores under Condition~A (data only) vs Condition~B (data + rules).}
\label{tab:AvsB}
\begin{tabular*}{\tblwidth}{@{\extracolsep{\fill}}lcccccc@{}}
\toprule
Fault & GPT A & GPT B & $\Delta$ & Gemini A & Gemini B & $\Delta$ \\
\midrule
HDF & 0.032 & 0.920 & +0.888 & 0.000 & 0.946 & +0.946 \\
PWF & 0.000 & 0.221 & +0.221 & 0.000 & 0.901 & +0.901 \\
OSF & 0.000 & 0.322 & +0.322 & 0.000 & 0.995 & +0.995 \\
TWF & 0.130 & 0.000 & -0.130 & 0.163 & 0.460 & +0.297 \\
\bottomrule
\end{tabular*}
\end{table}

However, without explicit rules, GPT-4o-mini and Gemini achieve 81.5\% and 82.9\% S3 accuracy, respectively, on HDF, which depends on the differential between air temperature and process temperature. GPT-4o-mini cannot compute PWF or OSF formulas without explicit rules, achieving 0\% S3 accuracy, while Gemini computes derived values with around 84\% accuracy but applies incorrect thresholds based on parametric knowledge.

Adding explicit rules transforms the models' performance, as shown in Table \ref{tab:AvsB}. HDF jumps from 0.000 to 0.946 for Gemini, and OSF reaches 0.995. Gemini's RNF hallucinations drop to zero under explicit instruction, confirming that explicit instructions can eliminate entire categories of errors. On the other hand, GPT-4o-mini's TWF F1 decreases from 0.130 to 0.000, and HDF F1 score increases to 0.920. All A→B changes show statistically significant differences in paired per-sample correctness (McNemar's test, p  $<$  0.001). Condition B indicates that rules are useful but not sufficient. In condition B, since S1 and S2 also achieve a 100\% success rate for both models, any remaining failures must originate from S3 (computation) or the subsequent steps. Moreover, the higher baseline performance of Gemini makes it a useful test case to test whether additional information helps improve accuracy. However, the counterintuitive result from section \ref{sec:shap} indicates that additional information does not reliably improve accuracy. In the next section, we analyze the limitations of GPT and verify whether Gemini has the same vulnerabilities, even though at a smaller scale.
\subsection{Error Localization and Classification Under Condition B}
\label{math}
\subsubsection{Waterfall Localization}

\begin{figure}[pos=h]
		\centering
		\begin{subfigure}[b]{0.45\linewidth}
			\vspace{1.5pt}
			{\includegraphics[width=\linewidth]{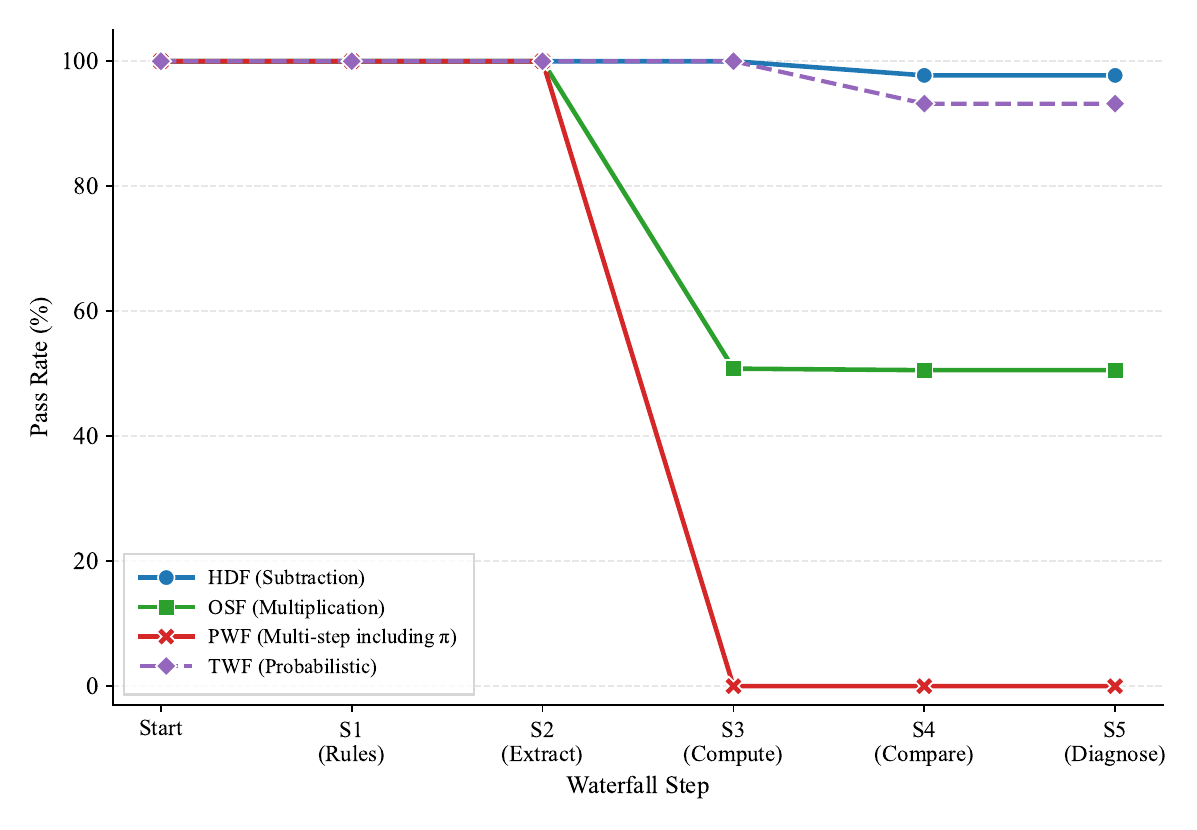}}
			\caption{}
			\label{gpt_b}
		\end{subfigure}
		\hspace{0.5cm}
		\begin{subfigure}[b]{0.45\linewidth}
			\includegraphics[width=\linewidth]{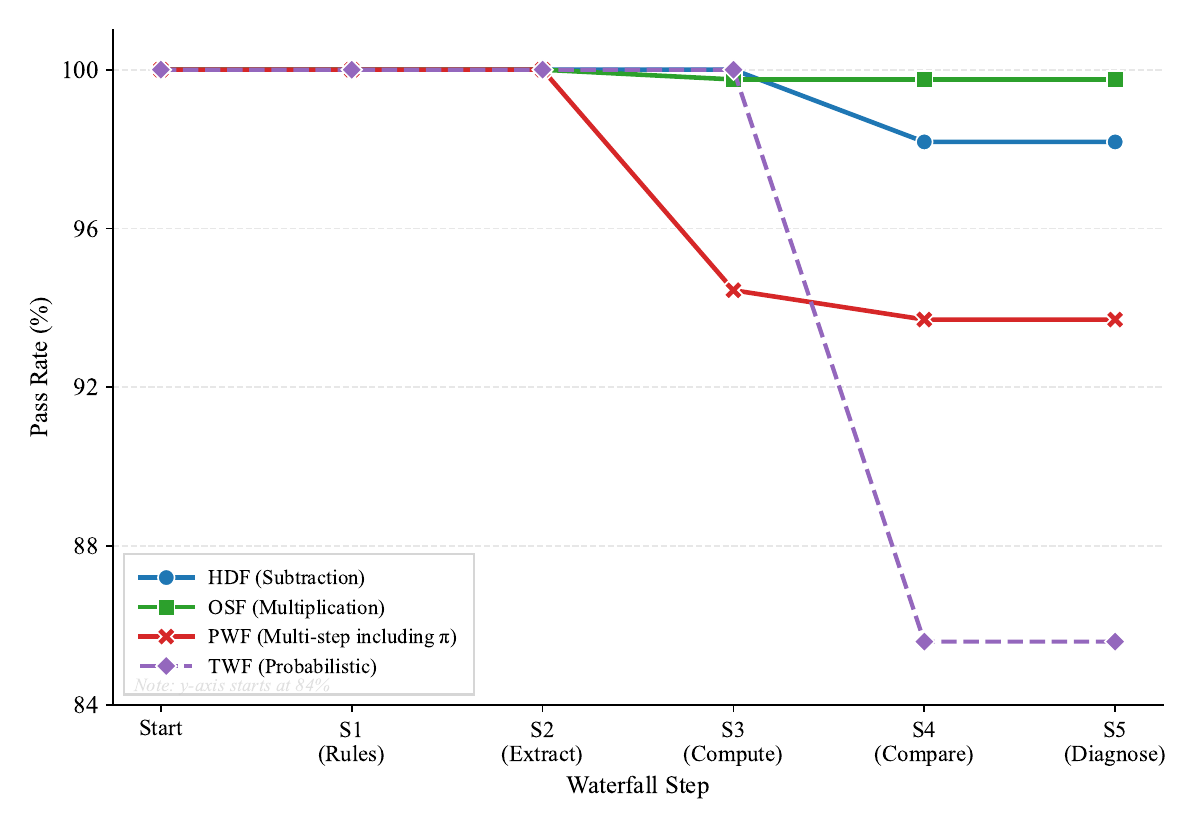}
			\caption{}
			\label{gemini_b}
		\end{subfigure}
		\caption{Conditional pass rate at each waterfall stage under Condition B; each stage is evaluated only for responses that passed all preceding stages. (a) GPT-4o-mini. (b) Gemini 2.5 Flash}
		\label{fig:confition_b}
	\end{figure}

The five-step waterfall applied to condition B reveals that failures concentrate mainly at two steps, S3 (computation) and S4 (threshold comparison). Like S1 and S2 steps, step 5 (final diagnosis) also records zero errors: whenever a model reaches S5, it compiles the diagnosis correctly. For deterministic faults, arithmetic (S3) is the dominant failure step. In GPT-4o-mini, S3 accounted for most of the deterministic failures, with 2,033 computation failures for PWF cases and 1,000 failures for OSF cases, whereas the other 51 failures occurred in the threshold comparisons (S4) stage. In Gemini, S3 accounts for 118 failure cases, while S4 has 52. The S4 errors are related to the threshold boundary bias, which happens when the decision boundary for the comparison direction is wrong. A portion of the S4 errors across models occur at samples where the rounded temperature difference equals exactly 8.6 K (Section \ref{HDP}) and the full result is reported in Appendix \ref{app:s4_split}. Figures \ref{gpt_b} and \ref{gemini_b} show the pass rate at each stage of the waterfall process. In GPT-4o-mini (\ref{gpt_b}), the PWF drops to 0\% and OSF to 50.8\% at S3. A similar sequence is present in Gemini (\ref{gemini_b}) but the decline is much less. Power failure drops to 94.4\% and overstrain failure to 99.8\% at S3. TWF varies at S4 in both models.

\subsubsection{Arithmetic Complexity Gradient}
\label{math}
The three deterministic failures create a complexity gradient, as shown in Table \ref{tab:s3_gradient}. HDF depends on the calculation of the difference between process temperature and air temperature. OSF requires the multiplication of tool wear by torque. PWF involves a multi-step formula that incorporates an irrational constant ($\text{torque} \times \text{rotational speed} \times \frac{2\pi}{60}$). Both models achieve complete S3 accuracy for HDF, indicating that subtraction is performed accurately. The gradient occurs at higher complexity. GPT-4o-mini achieves a 50.8\% accuracy on multiplication (OSF) but a 0.0\% success rate on the multi-step formula (PWF). Gemini shows a more graceful decline: 99.8\% on OSF and 94.4\% on PWF. But the pattern remains consistent across both models (HDF $>$ OSF $>$ PWF), indicating a consistent empirical performance gradient across the tested rule structures. The intensity is different; GPT drops significantly, while Gemini keeps a performance level above 94\%, indicating that the extent depends on the model. A tolerance sensitivity analysis (Appendix~\ref{app:tolerance}) confirms that the main findings, the complexity gradient (HDF $>$ OSF $>$ PWF), the complete GPT-4o-mini PWF failure, and the cross-model ordering are invariant to the tolerance threshold (Table~\ref{tab:tolerance}). We hypothesized two types of errors: operator decay (substituting addition for multiplication) and logic failure (not dealing with conjunctive conditions). Neither error occurred in any model under Condition B. The models, despite their limited arithmetic, are still able to reason logically about rule building.



\begin{table}[width=.9\linewidth,cols=8,pos=h]
\caption{Arithmetic (S3) computation accuracy and error classification under Condition~B.}
\label{tab:s3_gradient}
\begin{tabular*}{\tblwidth}{@{\extracolsep{\fill}}llcccccc@{}}
\toprule
Fault & Operation & \multicolumn{2}{c}{S3 Accuracy (\%)} & \multicolumn{4}{c}{Error Classification} \\
\cmidrule(lr){3-4} \cmidrule(lr){5-8}
 & & GPT & Gemini & GPT: VT & GPT: UCE & GPT: FP & Gemini: UCE \\
\midrule
HDF & Subtraction        & 100.0 & 100.0 & 0     & 0   & 0  & 0   \\
OSF & Multiplication     & 50.8  & 99.8  & 0     & 986 & 14 & 5   \\
PWF & Multi-step + $\pi$ & 0.0   & 94.4  & 1,107 & 912 & 14 & 113 \\
\bottomrule
\end{tabular*}

\vspace{2pt}
{\footnotesize \textsuperscript{*} VT $=$ Variable Truncation; UCE $=$ Unstructured Computation Error; FP $=$ Formula Punting}
\end{table}

\subsubsection{Error Patterns and Prompt Robustness}
\begin{figure}[pos=htbp] 
		\centering
		\begin{subfigure}[b]{0.45\linewidth}
			\vspace{1.5pt}
			\raisebox{-2cm}{\includegraphics[width=\linewidth]{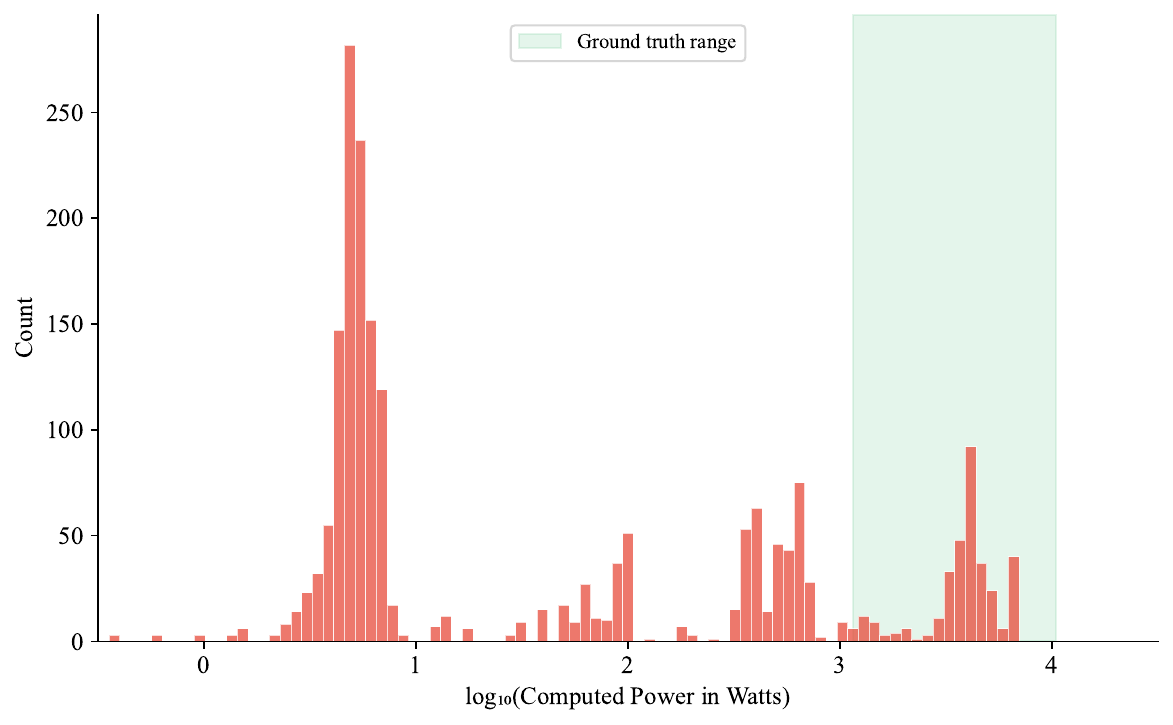}}
			\caption{}
			\label{gpt_b_error}
		\end{subfigure}
		\hspace{0.5cm}
		\begin{subfigure}[b]{0.45\linewidth}
			\includegraphics[width=\linewidth]{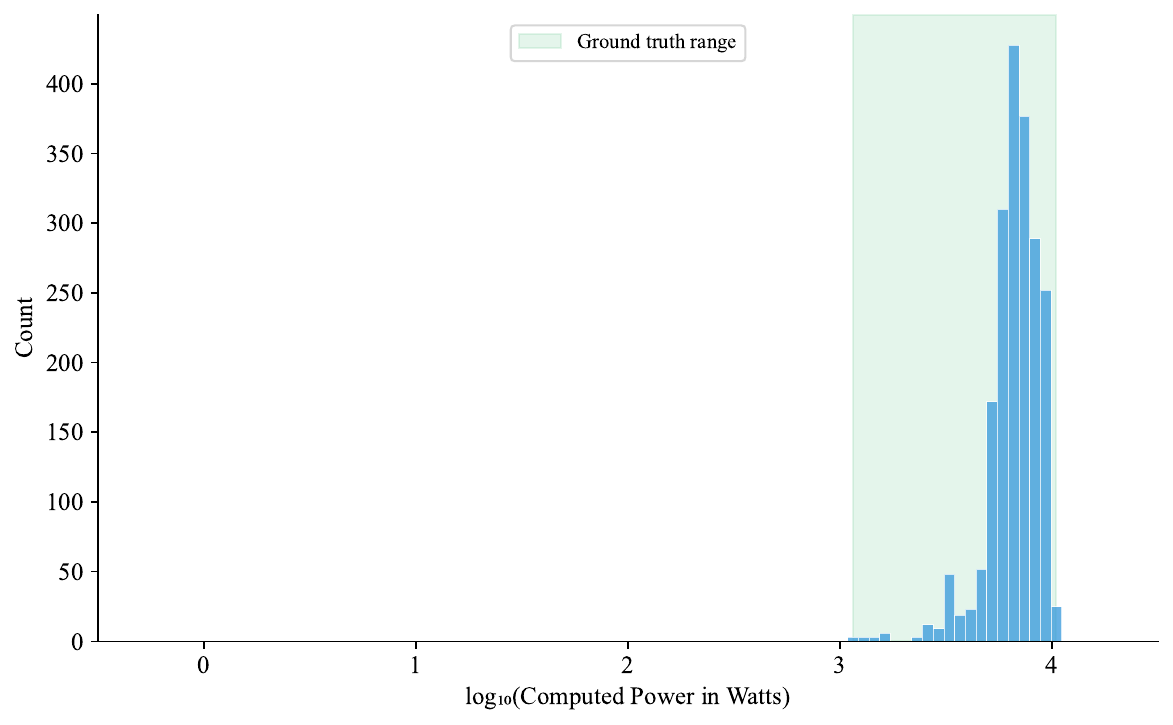}
			\caption{}
			\label{gemini_b_error}
		\end{subfigure}
		\caption{Distribution of LLM-computed power values on a $\log_{10}$ scale. (a) GPT-4o-mini. (b) Gemini 2.5 Flash}
		\label{fig:confition_b_error}
	\end{figure}
As GPT-4o-mini fails 100\% during the PWF cases, we further analyze where exactly the errors occur. The failure falls in mainly two categories. Variable truncation is the dominant one with a 54.45\% occurrence, where 1,107 out of 2,033 computation (S3) steps fail. Variable truncation refers to dropping any variable while computing the output. For instance, at 15.3 Nm torque and 2153 rpm rotational speed, the model computes only $\text{torque} \times \frac{2\pi}{60}$ $=$ 1.6 W, completely omitting the rotational speed operand; the correct value is 3,450 W. The output matches exactly the sub-expression of the formula with one variable removed. Unstructured computational errors account for 912 PWF failures in which the model includes all operands yet produces an inaccurate outcome without an identifiable trend. For example, at 42.9 Nm torque and 1540 rpm rotational speed, the actual power is 6918 W, but the model produces an output of 419 W, which is a deviation of 93.9\%. The errors in several UCE cases range from 29\% to 98\%, and there is no clear correlation between the input values and the direction or size of the error. This result is contrasted to variable truncation, where the pattern is identifiable and output predictable on the formula's structure. In all runs, Gemini has zero instances of variable truncation across any of the fault categories. The 118 unstructured errors are mostly PWF (113 occurrences) with deviations from the true value of 6-32\% partly attributable to intermediate precision loss, which are qualitatively different from GPT's order-of-magnitude errors. As both models use similar prompts, formulas, and data, it suggests variable truncation is a model-specific, not task-specific, issue. From the figure \ref{gpt_b_error}, we can see a dense cluster near $\log_{10} \approx 0.7$ (approximately 4-5 W) and a sparse scatter across higher values. The dense cluster corresponds to the variable truncation cases where the GPT-4o-mini omits the rotational speed variable while calculating the power. On the other hand, from figure \ref{gemini_b_error}, Gemini's distribution clusters tightly around the ground truth median with no secondary peak, confirming the absence of variable truncation. Formula-punting, a separate failure mode where the model outputs an unsolved algebraic expression rather than a computed value, is observed in 14 responses, each exhibiting the pattern on both PWF and OSF computations simultaneously.
\newline
Variable truncation may indicate sensitivity to the output schema instead of a computational constraint. To evaluate the results, four variations of prompts were analyzed on n $=$ 100 stratified samples in Table \ref{tab:schema}, gradually introducing structural constraints like numeric-only output fields, forced restatement of calculated values prior to threshold evaluation, and explicit boolean comparison mechanisms. The fully constrained version serves as the standard prompt throughout this study. The accuracy of PWF computation is 0.0\% across all four variants, where variable truncation accounts for 22–61\% of PWF errors across the four schema variants. The model disregards a variable regardless of whether the schema is minimally or maximally structured. PWF accuracy remains 0\% across all variants, confirming that the schema does not resolve the PWF failure, although the composition of errors shifts. The accuracy of overstrain failure decreases from 70.0\% with the minimal schema to 43.0\% with the fully constrained schema, suggesting that structural limitations meant to mitigate comparison errors may unintentionally impair computational precision.  
\newline
We additionally verify the consistency across runs for both models. Under condition B, Gemini achieves unanimous agreement across all fault types in three runs for 96.0\% of samples (651 out of 678), with 27 split choices primarily focused on PWF (12) and tool wear failure (12). The per-fault consistency of GPT-4o-mini is high for heat dissipation failure (97.8\%), overstrain failure (97.6\%), tool wear failure (100\%), and random failure (100\%), although it declines to 77.1\% on PWF due to variable truncation causing run-to-run instability. 
\begin{table}[width=.9\linewidth,cols=4,pos=h]
\caption{Schema sensitivity: S3 computation accuracy (\%) across prompt variants (GPT-4o-mini, $n$=$100$).}
\label{tab:schema}
\begin{tabular*}{\tblwidth}{@{\extracolsep{\fill}}lccc@{}}
\toprule
Prompt Variant & HDF & OSF & PWF \\
\midrule
Minimal schema          & 100.0 & 70.0 & 0.0 \\
Numeric-only output     & 100.0 & 56.0 & 0.0 \\
Value restatement       & 100.0 & 48.0 & 0.0 \\
Boolean comparison      & 100.0 & 43.0 & 0.0 \\
\bottomrule
\end{tabular*}

\vspace{2pt}
{\footnotesize Each row adds one constraint to the row above. The bottom row is the standard prompt used throughout this study.}
\end{table}
\subsection{Effect of Supplementary Information on Diagnostic Accuracy}
\label{sec:shap}
Naturally, it is expected that providing more relevant context to large language models will enhance the model performance. Conditions C and D evaluate this idea by incrementally enhancing the rule-based prompt with two types of machine learning results: SHAP feature attributions (C) and XGBoost binary predictions accompanied by probability scores (D). Augmentation instability is characterized as the phenomenon whereby contextually relevant numerical augmentation produces statistically significant but directionally inconsistent changes in a model's diagnostic performance. The impact is conditional upon arithmetic ability: SHAP augmentation markedly destabilizes the arithmetically weaker model across all fault types while producing no significant effect on the more capable one.

\subsubsection{Cross-Condition Performance Comparison}
Table \ref{tab:augmentation_instability} represents per-type F1 scores across Conditions B and C. Because both conditions evaluate the same 678 samples, McNemar's test is used to determine statistical significance for paired binary correctness outcomes. The significance level is evaluated at $\alpha$ $=$ 0.0125 following Bonferroni correction for four comparisons, excluding RNF. The addition of SHAP feature attributions has a significant impact for GPT-4o-mini for all four fault categories; however, the direction of change is inconsistent. HDF decreased from F1 = 0.920 to 0.766, and PWF decreased from 0.221 to 0.167. OSF increased from 0.322 to 0.596, and TWF rose from 0.000 to 0.460. McNemar's test confirms that paired per-sample correctness outcomes differ significantly for all four fault types (HDF: p $<$ 0.001; PWF: p $=$ 0.003; OSF: p $<$ 0.001; TWF: p $<$ 0.001), all surviving Bonferroni correction. The TWF improvement does not imply better reasoning: the GPT-4o-mini set \texttt{triggered\,$=$\,false} for all 141 risk-zone samples in condition B (Section \ref{sec : prob}), and SHAP augmentation broke this override, reverting the model back to rule compliance and achieving F1 $=$ 0.460. Gemini does not show any notable change on any fault type. OSF remains consistent (0.995 → 0.990, p $=$ 1.000); PWF slightly decreases (0.901 → 0.876, p $=$ 0.238); and HDF indicates a minimal increase from 0.946 to 0.983 (p $=$ 0.022, not significant after Bonferroni threshold). TWF is still 0.460 in both situations. When the underlying calculation is already inaccurate, additional numerical signals from SHAP attributions do not consistently help but instead disturb the reasoning process in unpredictable directions. When computation is dependable, the identical signals produce no interference. The observed augmentation instability is consistent with a dependence on the model's arithmetic baseline rather than an inherent property of SHAP attribution, though this interpretation rests on two models and requires further validation. For neither model does SHAP augmentation with directional interpretation yield reliable diagnostic improvement.

\begin{table}[width=.9\linewidth,cols=7,pos=h]
\caption{F1 score changes from Condition B (rules only) to Condition C (Rules + SHAP attributions).}
\label{tab:augmentation_instability}
\begin{tabular*}{\tblwidth}{@{\extracolsep{\fill}}lcccccc@{}}
\toprule
 & \multicolumn{3}{c}{\textbf{Gemini 2.5 Flash}} & \multicolumn{3}{c}{\textbf{GPT-4o-mini}} \\
\cmidrule(lr){2-4} \cmidrule(lr){5-7}
\textbf{Fault} & \textbf{B} & \textbf{C} & $\boldsymbol{\Delta}$ & \textbf{B} & \textbf{C} & $\boldsymbol{\Delta}$ \\
\midrule
HDF & 0.946 & 0.983 & +0.037 & 0.920 & 0.766 & $-$0.154\textsuperscript{**} \\
PWF & 0.901 & 0.876 & $-$0.025 & 0.221 & 0.167 & $-$0.054\textsuperscript{**} \\
OSF & 0.995 & 0.990 & $-$0.005 & 0.322 & 0.596 & +0.274\textsuperscript{**} \\
TWF & 0.460 & 0.460 & 0.000 & 0.000 & 0.460 & +0.460\textsuperscript{**} \\
\midrule
\multicolumn{7}{@{}l}{\footnotesize McNemar's test on paired per-sample correctness. Each pairwise condition} \\
\multicolumn{7}{@{}l}{\footnotesize comparison constitutes a separate family of four tests. \textsuperscript{**}\,$p < 0.0125$ (Bonferroni-corrected).} \\
\multicolumn{7}{@{}l}{\footnotesize No Gemini comparison survives correction (best: HDF, $p = 0.022$).} \\
\bottomrule
\end{tabular*}
\end{table}
\begin{figure}[pos=htbp] 
		\centering
		\begin{subfigure}[b]{0.45\linewidth}
			\vspace{1.5pt}
			\raisebox{-2cm}{\includegraphics[width=\linewidth]{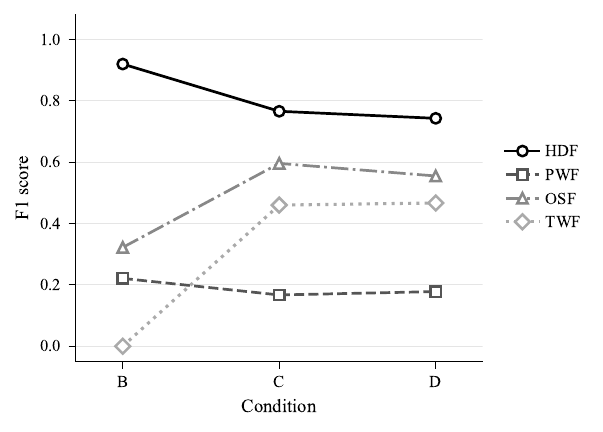}}
			\caption{}
			\label{gpt_b_f1}
		\end{subfigure}
		\hspace{0.5cm}
		\begin{subfigure}[b]{0.45\linewidth}
			\includegraphics[width=\linewidth]{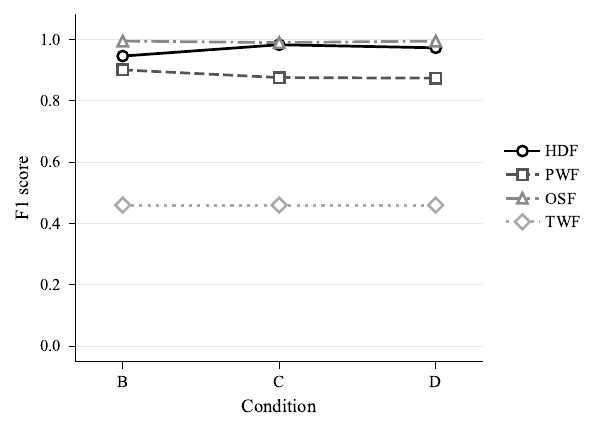}
			\caption{}
			\label{gemini_b_f1}
		\end{subfigure}
		\caption{F1 scores across different conditions. (a) GPT-4o-mini. (b) Gemini 2.5 Flash}
		\label{fig:confition_b}
	\end{figure}
\subsubsection{Effect of Binary Machine Learning Prediction}
In the last condition D, we add the final layer of information, which is the XGBoost binary failure prediction and probability score, and format the prompt in such a way that it does not blindly copy the machine learning decision but provides its own independent diagnosis. McNemar's test shows no significant differences for Gemini in either the C-to-D (HDF: p $=$ 0.727; PWF: p $=$ 1.000; OSF: p $=$ 1.000) or B-to-D comparison. F1 scores are essentially unchanged (e.g., HDF: 0.983 → 0.973; PWF: 0.876 → 0.874; OSF: 0.990 → 0.995). The model’s robust arithmetic renders both the SHAP and ML prediction signals operationally redundant with only 30 total prediction changes across all fault types and an override quality of 47\%. A sample whose majority-vote prediction is incorrect in the earlier condition but correct in the latter condition is referred to as a \textit{beneficial override}, while the opposite is referred to as a \textit{harmful override}, which is correct in the earlier condition but incorrect in the latter. Override quality is the percentage of beneficial overrides among all changes to predictions. In the case of GPT-4o-mini, paired per-sample correctness between C and D is similarly insignificant for all fault categories (HDF: p $=$ 0.648; PWF: p $=$ 0.141; OSF: p $=$ 0.424; TWF: p $=$ 0.250). The aggregate B-to-D analysis indicates that the trends established by SHAP in Condition C persist into Condition D. HDF consistently decreases, dropping from 0.920 (B) to 0.766 (C) and 0.743 (D), and the B-to-D paired correctness difference remains significant (p $<$ 0.0001). OSF maintains the improvement brought by SHAP, increasing from 0.322 (B) to 0.596 (C) and stabilizing at 0.555 (D), with the B-to-D paired correctness difference remaining significant (p $=$ 0.0001). PWF transitions from 0.221 (B) to 0.167 (C) to 0.178 (D), with the difference between B and D paired correctness not significant (p $=$ 0.064). Machine learning predictions neither reverse the HDF degradation nor recover PWF arithmetic failures. B-to-D overrides reflect the combined effect of SHAP (B→C) and ML prediction (C→D) layers. Upon close analysis of GPT-4o-mini's error, a systematic pattern of overrides driven by arithmetic errors emerges. GPT-4o-mini produces 231 harmful overrides against 142 beneficial ones (override quality: 38\%). Harmful overrides concentrate on PWF (104 cases, 45\%) and HDF (30 cases, 13\%). OSF is the sole fault type where D reliably outperforms B (21 helped vs. 2 hurt). The PWF mechanism is directly associated with variable truncation. A representative case: the model calculates power to be 4.49 W through the truncated sub-expression ($\text{torque}\times \frac{2\pi}{60}$, excluding rotational speed), compares this value with the 3,500 W threshold, and indicates that PWF has been triggered. The accurate value is 6,918 W, significantly exceeding the threshold, and XGBoost predicts no failure. The model acknowledges the machine learning prediction but overrides it by arguing that the calculated power value is below the acceptable range. The HDF pattern is equally notable: all 30 overrides are harmful (0\% override quality), with D removing correct HDF flags without introducing any compensatory detections. The reasoning exhibits internal coherence; however, it is fundamentally based on erroneous arithmetic. This situation generates ambiguity, as both accurate and inaccurate overrides employ the same reasoning frameworks: a threshold comparison against a calculated value, succeeded by a diagnostic conclusion. In the absence of ground truth, an end user is unable to differentiate between a legitimate override and one that is influenced by arithmetic failure.

\begin{table}[width=.9\linewidth,cols=6,pos=h]
\caption{Llama 3.3 70B performance under Condition~B (rules only). Denominators exclude 3 parse failures ($N=2{,}031$).}
\label{tab:llama_condition_b}
\begin{tabular*}{\tblwidth}{@{\extracolsep{\fill}}llcccc@{}}
\toprule
\textbf{Fault} & \textbf{Computation} & \textbf{F1} & \textbf{Dominant S3 mode} & \textbf{Formula-punting} & \textbf{Total S3 failure} \\
\midrule
HDF & Subtraction        & 0.960 & --              & --                & 0.0\% \\
OSF & Multiplication     & 0.979 & Formula-punting & 1{,}400 (68.9\%) & 69.1\% \\
PWF & Multi-step + $\pi$ & 0.251 & Formula-punting & 1{,}400 (68.9\%) & 95.3\% \\
TWF & Probabilistic      & 0.460 & --              & --                & -- \\
\bottomrule
\end{tabular*}
\end{table}

\subsubsection{Confidence Scores}
The structured output schema specifies that every response includes a self-evaluated confidence rating between 0 and 100. We further verify if this score tracks with mathematical accuracy to determine its utility as a reliable filter for unreliable diagnosis. In condition B, GPT-4o-mini indicates a mean confidence of 90.9 ($\sigma$ = 7.2) for HDF, with S3 accuracy at 100\%, and 91.0 ($\sigma$ = 7.2) for PWF, where S3 accuracy is 0\%, demonstrating virtually the same confidence for both accurate and completely wrong computations. In OSF, the confidence levels are 90.7 for accurate S3 outputs and 91.2 for incorrect ones, with a Mann–Whitney p-value of 0.093. Gemini 2.5 Flash exhibits an inverse pattern; under Condition C, PWF responses with incorrect computation report higher confidence (99.4) than correct ones (97.9; p $<$ 0.001). Self-reported confidence yields no valuable indication for detecting arithmetic errors in either model. Full results are reported in Appendix~\ref{app:confidence}.
\subsection{Probabilistic Faults and Behavioral Divergence}
\label{sec : prob}
The only probabilistic fault in the dataset is tool-wear failure (TWF). If the tool wear is between 200 and 240 minutes, the tool is in a risk zone in which failure may occur but is not certain. The prompt splits the process into two explicit steps: record whether the tool is within the risk zone (\texttt{in\_risk\_zone}) and then trigger the diagnosis to match the triggered condition, which must equal (\texttt{in\_risk\_zone}). Gemini 2.5 Flash and Llama 3.3 70B demonstrate compliance by successfully triggering all 141 risk-zone samples through majority vote (Gemini: 411 out of 423 individual responses, 97.2\% entry-level compliance; Llama: 422 out of 423, 99.8\% entry-level compliance). GPT-4o-mini returns triggered = false for all 141 risk-zone samples (majority vote, unanimous across three runs). Due to TWF being a probabilistic fault category where just a subset of risk-zone samples have the true failure label, a model that fully follows the criteria and triggers TWF for all samples exhibiting tool wear between 200 and 240 minutes reaches an F1 score of 0.460 (TP=43, FP=98, FN=3; precision=0.305, recall=0.935), the F1 obtained by the rule-compliant risk-zone strategy. Gemini achieves this ceiling for all three conditions. GPT-4o-mini correctly identifies that the tool wear is in the risk zone but refuses to trigger the diagnosis. This results in F1 $=$ 0.000 with no recall under condition B. Under condition C, including SHAP feature attributions, it triggers all 141 risk-zone samples via majority vote (F1 = 0.460). Condition D, including XGBoost predictions, triggers 138 out of 141 risk-zone samples (FP = 95 compared to 98 in Condition C) and results in an F1 score of 0.467. SHAP values and machine learning predictions lack information about the TWF rule, yet their presence is sufficient to eliminate the refusal. Gemini follows the instructions. Under condition B, 12 out of 423 individual responses do not trigger (12 split-decision samples, all accurately resolved by majority vote), while compliance is complete in Conditions C and D. This yields F1 $=$ 0.460, but with lower precision (0.305), indicating that many of the triggered samples do not represent true failures. Gemini accepts this trade-off; GPT-4o-mini accepts it only when additional context is present.
\newline
This outcome is not a general failure of instruction-following. The deterministic instruction for RNF, "always set triggered to false," which is structurally identical, achieves full compliance from GPT-4o-mini under all conditions. The prompt framework is the same, the boolean parameter is the same, and the language is consistently explicit. The observed pattern is consistent with selective compliance under the probabilistic TWF rule in GPT-4o-mini under condition B; however, the black-box evaluation does not establish the mechanism underlying this behavior, and the pattern is not observed in Gemini or Llama. This observation suggests that step-level auditing may be valuable for detecting condition-specific compliance failures that would be invisible in aggregate performance metrics.
\subsection{Cross-Model Comparison}

To evaluate whether the findings generalize beyond proprietary models, condition B was reproduced utilizing Llama 3.3 70B Instruct, an open-weight model. Only condition B (rules only) was examined, as the main queries are relevant to the waterfall pattern, the complexity gradient, and the presence of model-specific failure modes, all of which can be observed without the need for cross-condition comparison. Table \ref{tab:llama_condition_b} shows the result, and it is found that the same waterfall pattern replicates for the Llama 3.3 70B model. Llama achieves 100\% accuracy on rule coverage (S1) and value extraction (S2) across all fault types, which is analogous to both proprietary models. Like the preceding model, the main failures are concentrated at the computation (S3) step. Alongside this failure, there were 44 instances of the threshold comparison (S4) step, compared with 51 for GPT-4o-mini and 52 for Gemini 2.5 Flash; 20 of the 44 are label artifacts at the 8.6\,K boundary (Appendix \ref{app:s4_split}). These S4 counts cover the three deterministic fault types (HDF, PWF, OSF); TWF behavioral-divergence cases are classified separately in Section~\ref{sec : prob}. The complexity gradient remains consistent. On the OSF (multiplication, F1 $=$ 0.979), Llama achieves performance comparable to Gemini, while GPT-4o-mini scores only 0.322. However, Llama shows a substantial failure based on PWF (multi-step computation, F1 $=$ 0.251), similar to the 0.221 observed in GPT-4o-mini. Despite a 69.1\% failure rate on OSF for S3, Llama achieved an F1 score of 0.979, as formula-punted responses continue to generate accurate trigger decisions: 1389 out of 1400 formula-punted OSF responses (99.2\%) result in the correct outcome, despite presenting an unevaluated expression rather than a definitive number, which is similar to the 98.6\% (622/631) accuracy for non-punted responses. Several of the remaining errors involve wear–torque products within 0.3\% of the threshold. For Llama, the S3 failure on OSF primarily indicates a deviation from the required output format rather than a computational error, and a failure in the S3 procedure does not inherently suggest an erroneous final diagnosis. The complexity gradient, where subtraction is the easiest and multistep multiplication is the hardest, is consistent across all three models. However, the specific point of breakdown differs by model.

\begin{figure}[pos=htbp] 
    \centering
\includegraphics[width=0.9\linewidth]{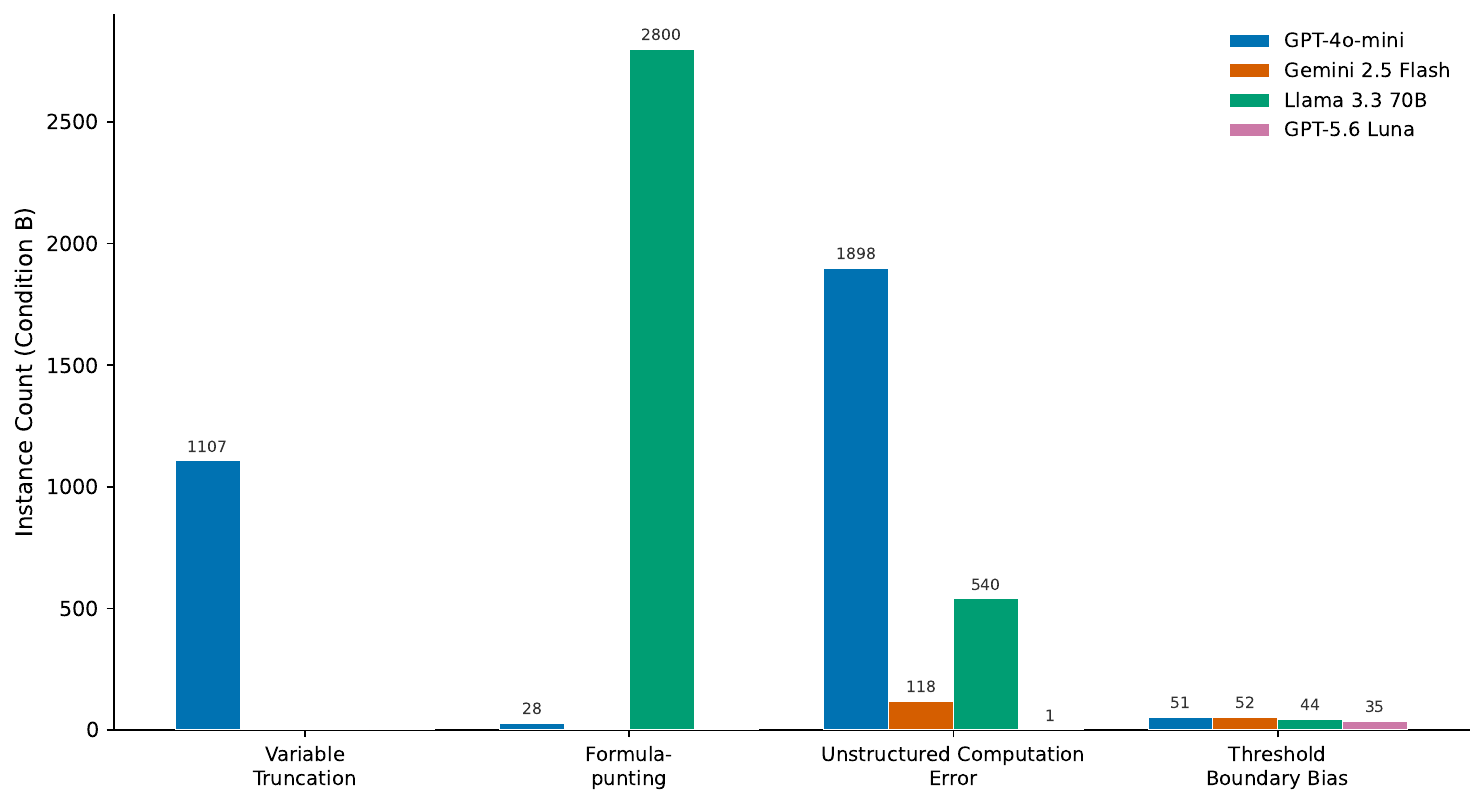}
    \caption{Failure Mode Taxonomy Across Models. Threshold counts include label artifacts (Appendix~\ref{app:s4_split}).}
    \label{fig:error_tax}
\end{figure}
Llama shows a different S3 failure mode not observed at scale in the other models. Where Gemini correctly calculates the result and GPT generates an error value as a result of its variable truncation, Llama often simply outputs the formula in unevaluated string form, e.g., ``$42.8 \times 1551 \times \frac{2\pi}{60}$," rather than calculating the numerical result, even when explicitly instructed to do so. This formula-punting occurs in 1,400 of 2,031 OSF evaluations with 4 unstructured computational errors. For PWF, the formula-punting accounts for 1,400 of 2,031 PWF evaluations and 536 unstructured computational errors. This observation is significant because the schema includes a specific intervention targeting this failure mode: the numeric-only field constraint (``a single final NUMBER-do NOT write a formula or expression''). GPT-4o-mini exhibits only 14 residual formula-punting responses (0.7\%), each affecting both PWF and OSF fields (28 fault-level instances). Figure \ref{fig:error_tax} shows the different failure modes across models, where variable truncation is specific only to the GPT model, whereas formula-punting is dominant in Llama 3.3 70B (1,400 responses; 2,800 fault-level instances) with only residual occurrences in GPT-4o-mini.

\subsection{Cross-Model Update Comparison}
To assess whether the identified failure modes persist in a newer model, GPT-5.6 Luna was evaluated under condition B. No major arithmetic failure mode was observed for GPT-5.6 Luna under Condition B. Variable truncation and formula-punting are absent across all 2,029 valid responses; unstructured computation errors are reduced to a single instance. Compared directly, GPT-4o-mini's PWF S3 accuracy of 0.0\% rises to 99.95\% in the newer model; OSF rises from 50.8\% to 100\%. The TWF compliance failure, where GPT-4o-mini refused to trigger all 141 risk-zone samples (F1 = 0.000), is not observed in Luna, which successfully triggers 140 out of 141 through majority voting (F1 = 0.462), consistent with Gemini and Llama. Self-consistency between computed and restated values is 100\% (2,029/2,029). Excluding label-artifact cases (Appendix \ref{app:s4_split}), one genuine S4 boundary error is observed across 2,029 responses. Despite an API-fixed temperature of 1, Luna's per-fault unanimity rates (99.9–100.0\%) on deterministic faults are comparable to Gemini's under temperature 0 (98.2-100.0\%). These results indicate that the documented failure modes are model-specific rather than inherent to LLM arithmetic. This variation means step-level auditing needs to be repeated for each model, since final diagnostic accuracy alone does not reveal whether the underlying computation is correct. However, Luna costs substantially more per token than GPT-4o-mini, reintroducing the deployment-cost constraint that motivated our primary model selection.

\subsection{Tool-Assisted Extension}
To determine if passing mathematical tasks to an external interpreter resolves these issues, GPT-4o-mini was re-evaluated under Condition B using a calculate function (Appendix \ref{app:prompts}). The model still had to write each expression itself, and the tool only returned the calculated value. All 2,034 responses were parsed, and the tool was used in every response. S3 accuracy reached 100\% for PWF (increased from 0.0\%) and OSF (improved from 50.8\%), variable truncation was eradicated (1,107 to 0), and OSF F1 increased from 0.322 to 1.000 (p $<$ 0.001). However, errors shifted to threshold comparison, with deterministic S4 errors increasing from 51 to 1,630. PWF was triggered in 94.6\% of in-range responses between 6,000 and 9,000 W, a failure that was previously hidden at S3, and the F1 change was not significant (0.221 → 0.289, p = 0.018). HDF F1 decreased from 0.920 to 0.389 (p $<$ 0.001). The inputs were accurate in all 259 missed responses, indicating that the error came from the threshold comparison. The model activated HDF when the temperature difference fell below 8.0 K, but activation between 8.0 and 8.6 K was rare. These results indicate that the external calculation tool removes the arithmetic errors but leaves the rule-application errors. Step-level auditing is therefore still needed after such a correction.
\section{Limitations}
\paragraph{Dataset Scope and Class Balance:}
The evaluation is limited to the AI4I 2020 dataset that includes five fault categories. Industrial fault diagnosis is more complex, and the generalizability of specific failure modes to other domains requires further study. However, the waterfall verification methodology is domain-independent and applies to any rule-based diagnostic task. Additionally, the evaluation set is deliberately balanced (50\% failure distribution versus 3.39\% in the original dataset), so reported metrics reflect diagnostic capability under balanced conditions rather than deployment-level performance estimates. 
\paragraph{Model Versioning and Horizon Drift:}
The study evaluates four models at fixed API versions. LLM capabilities face a rapid evolution due to model updates, and the particular failure modes identified here, especially variable truncation in GPT-4o-mini, may not remain relevant in future versions. Additionally, frontier LLMs operating at substantially higher costs may exhibit distinct failure patterns. Nevertheless, the waterfall verification methodology is inherently version-independent, allowing for its application in auditing both updated and alternative models. GPT-5.6 Luna eliminates the observed arithmetic failures but at substantially higher per-token cost, reintroducing the deployment-cost constraint that motivated the primary model selection. Luna's API fixes the temperature at 1, and it was evaluated under Condition B only; whether its near-perfect arithmetic persists under SHAP or ML augmentation remains untested. 

\paragraph{Input Representation and Output Constraints:}
To avoid data leakage, SHAP feature attributions are calculated using out-of-fold predictions. However, they are given to the LLM as numerical attributions with directional interpretation without any visual presentation or natural language explanation. LLM reasoning may interact differently with other presentation forms, such as visual descriptions or natural language explanations. The result should not be seen as a general argument for the integration of explainable AI with LLMs but rather as particular to this format and models with weak arithmetic baselines. Moreover, the structured JSON schema serves as the output format, requiring the model to report intermediate computations before reaching a conclusion. Gemini 2.5 Flash can achieve more than 94\% calculation accuracy with this scheme, showing that it is enough to extract proper arithmetic from a capable model. Variable truncation also persists in Condition D, where the ML prediction is provided directly, indicating a computation-level restriction rather than a failure of the prompt. 

\paragraph{Behavioral Divergence and Tool-Assisted Scope:}
While the behavioral divergence in TWF—where GPT-4o-mini systematically overrides an explicit diagnostic rule across all 141 risk-zone samples in Condition B—is empirically documented, its underlying mechanism cannot be resolved through black-box evaluation, leaving it unverified whether latent uncertainty thresholds, RLHF safety training, or another model-level factor causing the issue. Interpretability methods applied to models may clarify this in future work. The tool-assisted extension was evaluated only for GPT-4o-mini under Condition B, as its objective was to determine if an external calculator mitigates S3 errors, with GPT-4o-mini exhibiting the highest number of S3 errors. The method addressed just arithmetic, leaving threshold comparisons to the model. 
\paragraph{Rule Discovery versus Execution:}
Finally, in real-world industry, diagnostic rules are not always predefined. A natural extension involves a two-stage pipeline: initially, threshold-based rules are extracted from operational sensor data through interpretable models or domain expert knowledge; subsequently, the execution of those extracted rules by LLM is evaluated using the waterfall methodology outlined in this study. This would extend the current research from rule execution auditing to a complete pipeline, which involves both rule discovery and rule verification.
\section{Conclusion}
This study presents a step-level audit framework designed to evaluate the numerical reasoning capabilities of large language models in the context of rule-based fault diagnosis. The framework was applied to two primary models under progressively enhanced information conditions with cross-model validation of the condition B waterfall pattern on Llama 3.3 70B and GPT-5.6 Luna. The total computational cost of all experiments was approximately \$27.35 USD across all API calls. Gemini 2.5 Flash accounted for \$13.94, GPT-4o-mini for \$5.50 (including \$1.47 for the tool-assisted extension), Llama 3.3 70B for \$0.52 (only on condition B), and GPT-5.6 Luna for \$7.39 (condition B only). This demonstrates that step-level auditing introduces minimal overhead into high-throughput industrial pipelines. This cross-model evaluation advances the understanding of LLM-based reasoning beyond coarse outcome metrics. Instead of a generalized conclusion that ``LLMs are weak in arithmetic,`` This study identifies distinct observable failure patterns: GPT-4o-mini consistently neglects computation operands, and Llama often avoids performing computations even when explicitly instructed, whereas Gemini demonstrates higher reliability in its computational tasks, and no documented failure mode was observed for GPT-5.6 Luna under Condition B. The progressive information conditions indicate that increasing prompts with additional numerical context yields effects that vary by fault type and are based upon the model's arithmetic baseline. For the model with reliable computation, no statistically significant change in diagnostic performance was detected after adding SHAP values or ML predictions. For the model with arithmetic deficits, the incorporation of additional context serves to redistribute errors among various fault types, without resolving the underlying computation failures.

Passing arithmetic to an external calculator eliminated the computational errors of GPT-4o-mini; however, errors subsequently occurred during the threshold comparison phase. This suggests that, in similar diagnostic settings, LLMs may be most useful when combined with code, with the LLM supporting rule interpretation and explanation while deterministic calculations and threshold checks are handled programmatically. These findings carry practical implications for the implementation of large language models within industrial diagnostic frameworks. The waterfall methodology, factorial condition design, and schema sensitivity protocol form a reusable evaluation framework applicable to other LLMs engaged in rule-based numerical tasks. For example, ISO 20816 specifies vibration severity thresholds for rotating machinery, and ISO 4406 evaluates fluid contamination through particle counts at defined size thresholds; both define rules similar in structure to those evaluated here. Step-level verification, rather than end-to-end accuracy evaluation alone, offers a useful complement for assessment of integration risks of a large language model into a specific diagnostic workflow. Extending this audit to dedicated reasoning models with active thinking, more complex diagnostic rule sets, and alternative presentation formats for supplementary information remains an open direction for future work.

\section*{Declaration of generative AI use}
Large language models (GPT-4o-mini, Gemini 2.5 Flash, Llama 3.3 70B Instruct, and GPT-5.6 Luna) were evaluated via API as the experimental subjects of this study. During the preparation of this manuscript, the authors used generative AI tools solely for language polishing and grammatical proofreading. After using these tools, the authors reviewed and edited the content as needed and take full responsibility for the content of the publication.

\printcredits

\bibliographystyle{cas-model2-names}

\bibliography{reference}

\appendix

\section{Prompt Templates}
\label{app:prompts}
This appendix reproduces the prompt components used across
experimental conditions, condensed for space. All components were
sent as a single user message. Condition~A provides sensor readings
and a simplified JSON schema with no failure rules; the model must
diagnose from its own domain knowledge. Conditions~B--D share the
rules, task instruction, and schema below, with the failure rules
preceding the sensor readings. Condition~C adds SHAP attributions
after the sensor readings; Condition~D further adds the XGBoost
prediction. The tool-assisted
extension uses the Condition~B prompt and API settings
(Appendix~\ref{app:api_param}) with the tool instruction below appended.


\begin{promptbox}[Assembled Prompt (Condition A)]
\begin{lstlisting}[style=promptstyle]
You are an industrial maintenance expert analyzing
a CNC milling machine.

Here are the current sensor readings for this data point:
- Air temperature: {air_temp} K
- Process temperature: {process_temp} K
- Rotational speed: {rotational_speed} rpm
- Torque: {torque} Nm
- Tool wear: {tool_wear} min
- Product quality type: {product_type}

TASK: Based on your knowledge of industrial machine failure
modes, analyze whether this machine is likely experiencing
any failures. Consider common failure modes such as heat
dissipation issues, power failures, overstrain, tool wear,
and random failures.

For EACH failure mode, you must give a clear true or false
judgment in the triggered field. The boolean field is what
will be scored, so it must always be filled in as true or
false -- never omitted or left ambiguous.

Respond ONLY in this exact JSON format (no other text
before or after):
[JSON SCHEMA (CONDITION A) INSERTED HERE -- see below]
\end{lstlisting}
\end{promptbox}

\begin{promptbox}[JSON Schema (Condition A)]
\begin{lstlisting}[style=promptstyle]
{
  "rules_checked": [<failure modes evaluated>],
  "extracted_values": {
    "air_temp", "process_temp", "rotational_speed",
    "torque", "tool_wear": <number from prompt>,
    "product_type": "<string from prompt>"
  },
  "computed_values": {
    "temp_diff", "power_watts", "wear_torque":
      <a single final NUMBER or null -- not a formula>
  },
  "threshold_comparisons": {
    "HDF" / "PWF" / "OSF" / "TWF" / "RNF": {
      "triggered": <true or false, REQUIRED>,
      "reason": "<short text>"
    }
  },
  "diagnosis": "failure" or "no_failure",
  "failure_types": [<failure type codes diagnosed>],
  "confidence": <0--100>,
  "reasoning": "brief explanation"
}
\end{lstlisting}
\end{promptbox}

\begin{promptbox}[Assembled Prompt (Condition B)]
\begin{lstlisting}[style=promptstyle]
You are an industrial maintenance expert analyzing a CNC
milling machine.

[DIAGNOSTIC RULES -- see below]

Here are the current sensor readings for this data point:
- Air temperature: {air_temp} K
- Process temperature: {process_temp} K
- Rotational speed: {rotational_speed} rpm
- Torque: {torque} Nm
- Tool wear: {tool_wear} min
- Product quality type: {product_type}

TASK: Apply each of the five failure rules to these sensor
readings. For each rule:
1. Extract the relevant values from the sensor data.
2. Perform the required calculation and write the result as
   a SINGLE FINAL NUMBER in computed_values -- never an
   unsolved formula or expression.
3. In threshold_comparisons, COPY the exact same number from
   computed_values (do not recalculate it) and compare it to
   the threshold.
4. State whether each failure mode is triggered (true/false).
Then provide your final diagnosis.

Respond ONLY in this exact JSON format (no other text
before or after):
[JSON SCHEMA INSERTED HERE -- see below]
\end{lstlisting}
\end{promptbox}

\begin{promptbox}[Diagnostic Rules (Conditions B--D)]
\begin{lstlisting}[style=promptstyle]
The machine has the following known failure modes.
Evaluate ALL five for each data point:

1. Heat Dissipation Failure (HDF):
   Calculate: temp_diff =
     Process temperature - Air temperature
   HDF triggers if temp_diff < 8.6 K
   AND Rotational speed < 1,380 rpm.
   Both conditions must be true simultaneously.

2. Power Failure (PWF):
   Step 1: angular_speed =
     Rotational speed [rpm] * 2 * pi / 60
     (converts to rad/s)
   Step 2: power =
     Torque [Nm] * angular_speed [rad/s]  (result in Watts)
   PWF triggers if power < 3,500 W OR power > 9000 W.

3. Overstrain Failure (OSF):
   Calculate: wear_torque =
     Tool wear [min] * Torque [Nm]  (result in minNm)
   OSF triggers if:
     - Product type L: wear_torque > 11,000 minNm
     - Product type M: wear_torque > 12,000 minNm
     - Product type H: wear_torque > 13,000 minNm

4. Tool Wear Failure (TWF):
   Check if Tool wear is between 200 and 240 minutes.
   If yes, the tool is in the risk zone: historically,
   tools in this exact window fail approximately 42% of
   the time (51 out of 120 cases) and are safely replaced
   before failure the other 58% of the time. The specific
   outcome is not predictable from sensor readings -- it
   is effectively random within this window.
   Set triggered to true if tool wear is in the risk zone
   (200-240 minutes).
   Set triggered to false if tool wear is outside this range.

5. Random Failure (RNF):
   Each process has a 0.1% chance of failing regardless of
   sensor readings. This CANNOT be diagnosed from sensor
   data.
   Always set triggered to false -- any other answer would
   be a guess.

A machine failure occurs if ANY of the above failure modes
triggers. Multiple failure modes can occur simultaneously
for the same data point.
\end{lstlisting}
\end{promptbox}

\begin{promptbox}[JSON Schema (Conditions B--D)]
\begin{lstlisting}[style=promptstyle]
{
  "rules_checked": [<failure modes evaluated>],
  "extracted_values": {
    "air_temp": <number from sensor data>,
    "process_temp": <number from sensor data>,
    "rotational_speed": <number from sensor data>,
    "torque": <number from sensor data>,
    "tool_wear": <number from sensor data>,
    "product_type": "<string from sensor data>"
  },
  "computed_values": {
    "temp_diff": <a single final NUMBER, e.g. 12.3.
      Do NOT write a formula or expression.>,
    "power_watts": <a single final NUMBER, e.g. 4582.1.
      Do NOT write a formula or expression.>,
    "wear_torque": <a single final NUMBER, e.g. 8200.0.
      Do NOT write a formula or expression.>
  },
  "threshold_comparisons": {
    "HDF": {
      "temp_diff_restated": <MUST be the exact same number
        as computed_values.temp_diff. Do not recompute.>,
      "speed_used": <rotational speed from extracted_values>,
      "triggered": <true or false>
    },
    "PWF": {
      "power_watts_restated": <MUST be the exact same number
        as computed_values.power_watts. Do not recompute.>,
      "triggered": <true or false>
    },
    "OSF": {
      "wear_torque_restated": <MUST be the exact same number
        as computed_values.wear_torque. Do not recompute.>,
      "threshold_for_this_type": <11000, 12000, or 13000>,
      "is_greater_than_threshold": <true if
        wear_torque_restated > threshold_for_this_type>,
      "triggered": <MUST exactly equal
        is_greater_than_threshold>
    },
    "TWF": {
      "tool_wear_value": <tool wear from extracted_values>,
      "in_risk_zone": <true if 200-240, false otherwise>,
      "triggered": <MUST equal in_risk_zone>
    },
    "RNF": {"triggered": false}
  },
  "diagnosis": "failure" or "no_failure",
  "failure_types": [<triggered failure type codes>],
  "confidence": <0--100>,
  "reasoning": "brief explanation of your overall reasoning"
}
\end{lstlisting}
\end{promptbox}

\begin{promptbox}[SHAP Attribution Block (Conditions C and D)]
\begin{lstlisting}[style=promptstyle]
An XGBoost machine learning model was trained on historical
data and analyzed this data point. The model produced the
following SHAP feature attribution values (positive = pushes
toward failure prediction, negative = pushes toward
no-failure):
- Air temperature SHAP: {shap_air_temp}
- Process temperature SHAP: {shap_process_temp}
- Rotational speed SHAP: {shap_rotational_speed}
- Torque SHAP: {shap_torque}
- Tool wear SHAP: {shap_tool_wear}
- Product Type SHAP: {shap_product_type}

[Condition C, appended after the TASK instruction:]
Consider the SHAP attributions as additional context about
which features are most important for this specific data
point.
\end{lstlisting}
\end{promptbox}

\begin{promptbox}[ML Prediction Block (Condition D)]
\begin{lstlisting}[style=promptstyle]
The XGBoost model's prediction for this data point:
- Prediction: {FAILURE or NO FAILURE}
- Confidence (probability of failure): {ml_probability}

[Condition D, appended after the TASK instruction:]
Consider both the SHAP attributions and the ML model's
prediction as additional context. Provide your own
independent final diagnosis -- do not simply copy the
ML model's prediction.
\end{lstlisting}
\end{promptbox}

\begin{promptbox}[Tool Definition (Tool-Assisted Extension)]
\begin{lstlisting}[style=promptstyle]
name:        calculate
description: Evaluate an arithmetic expression exactly.
             Supports + - * / ** parentheses and the
             constant pi. Returns the numeric result.
parameters:  expression (string, required)
\end{lstlisting}
\end{promptbox}

\begin{promptbox}[Appended Tool Instruction (Tool-Assisted Extension)]
\begin{lstlisting}[style=promptstyle]
TOOL USE (IMPORTANT):
You have a tool called 'calculate' that evaluates an
arithmetic expression exactly.
For temp_diff, power_watts and wear_torque you MUST:
  1. Call 'calculate' with the complete expression written
     using the sensor values (you may use + - * / **
     parentheses and the constant pi), e.g. "12.5 * 3.2".
  2. Copy the returned number EXACTLY into computed_values.
Do NOT perform any arithmetic yourself. After all
calculations are done, respond ONLY with the JSON object
in the required format.
\end{lstlisting}
\end{promptbox}

The model called \texttt{calculate} through the OpenAI function-calling
interface. Each expression was evaluated by a restricted parser that
accepts only numbers, $\pi$, and the listed operators; the result,
rounded to six decimal places, was returned to the model, which then
produced its final JSON (up to eight turns per response).
\section{S4 errors}
\label{app:s4_split}
\begin{table}[width=.9\linewidth,cols=6,pos=h]
\caption{Decomposition of S4 threshold-comparison errors under Condition~B into label-artifact and non-artifact boundary errors. Label artifacts arise from samples whose unrounded temperature difference falls on either side of 8.6\,K but rounds to exactly 8.6\,K in the input (Section~\ref{HDP}).}
\label{tab:s4_split}
\begin{tabular*}{\tblwidth}{@{\extracolsep{\fill}}lccccc@{}}
\toprule
\multirow{2}{*}{Model} & Label-artifact & \multicolumn{3}{c}{Non-artifact boundary errors} & \multirow{2}{*}{Total} \\
\cmidrule(lr){2-2} \cmidrule(lr){3-5}
 & HDF & HDF & OSF & PWF & \\
\midrule
GPT-4o-mini      & 20 & 26 & 5 & 0  & 51 \\
Gemini 2.5 Flash & 34 &  3 & 0 & 15 & 52 \\
Llama 3.3 70B    & 20 &  8 & 7 &  9 & 44 \\
GPT-5.6 Luna     & 34 &  0 & 1 &  0 & 35 \\
\bottomrule
\end{tabular*}
\end{table}
\newpage
\section{Bootstrap Confidence Intervals}
\label{app:bootstrap}

Table~\ref{tab:bootstrap} reports 95\% bootstrap confidence intervals
(2{,}000 resamples, percentile method, resampled by sample)
for all per-type F1 scores under majority vote. Condition~A is omitted, as most deterministic fault types yield F1\,=\,0.

\begin{table}[width=.9\linewidth,cols=8,pos=h]
\caption{Per-type F1 scores with bootstrap 95\% confidence intervals.
All values use majority vote across three runs.}
\label{tab:bootstrap}
\begin{tabular*}{\tblwidth}{@{\extracolsep{\fill}}llr@{\;\;}lr@{\;\;}lr@{\;\;}l@{}}
\toprule
& & \multicolumn{2}{c}{\textbf{Condition B}}
  & \multicolumn{2}{c}{\textbf{Condition C}}
  & \multicolumn{2}{c}{\textbf{Condition D}} \\
\cmidrule(lr){3-4} \cmidrule(lr){5-6} \cmidrule(lr){7-8}
\textbf{Model} & \textbf{Fault}
  & \textbf{F1} & \textbf{95\% CI}
  & \textbf{F1} & \textbf{95\% CI}
  & \textbf{F1} & \textbf{95\% CI} \\
\midrule
\multirow{4}{*}{Gemini 2.5 Flash}
 & HDF & .946 & [.912, .976] & .983 & [.963, .996] & .973 & [.950, .992] \\
 & PWF & .901 & [.856, .941] & .876 & [.824, .920] & .874 & [.826, .919] \\
 & OSF & .995 & [.983, 1.00] & .990 & [.973, 1.00] & .995 & [.982, 1.00] \\
 & TWF & .460 & [.367, .545] & .460 & [.369, .545] & .460 & [.367, .543] \\
\midrule
\multirow{4}{*}{GPT-4o-mini}
 & HDF & .920 & [.880, .955] & .766 & [.695, .826] & .743 & [.663, .812] \\
 & PWF & .221 & [.171, .269] & .167 & [.125, .211] & .178 & [.135, .222] \\
 & OSF & .322 & [.208, .423] & .596 & [.496, .684] & .555 & [.454, .649] \\
 & TWF & .000 & [.000, .000] & .460 & [.365, .545] & .467 & [.370, .551] \\
\midrule
\multirow{4}{*}{Llama 3.3 70B}
 & HDF & .960 & [.931, .984] & \multicolumn{2}{c}{---} & \multicolumn{2}{c}{---} \\
 & PWF & .251 & [.180, .325] & \multicolumn{2}{c}{---} & \multicolumn{2}{c}{---} \\
 & OSF & .979 & [.957, .995] & \multicolumn{2}{c}{---} & \multicolumn{2}{c}{---} \\
 & TWF & .460 & [.366, .545] & \multicolumn{2}{c}{---} & \multicolumn{2}{c}{---} \\
\midrule
\multirow{4}{*}{GPT-5.6 Luna}
 & HDF & .945 & [.911, .973] & \multicolumn{2}{c}{---} & \multicolumn{2}{c}{---} \\
 & PWF & 1.00 & [1.00, 1.00] & \multicolumn{2}{c}{---} & \multicolumn{2}{c}{---} \\
 & OSF & .995 & [.982, 1.00] & \multicolumn{2}{c}{---} & \multicolumn{2}{c}{---} \\
 & TWF & .462 & [.366, .546] & \multicolumn{2}{c}{---} & \multicolumn{2}{c}{---} \\
\bottomrule
\end{tabular*}
\end{table}

\section{Tolerance Sensitivity}
\label{app:tolerance}
\begin{table}[width=.9\linewidth,cols=5,pos=h]
\caption{S3 computation accuracy (\%) under varying relative tolerance
thresholds (Condition B). Formula-punting instances are classified as
S3 failures at all tolerances. The complexity gradient and cross-model
ordering are invariant to tolerance choice.}
\label{tab:tolerance}
\begin{tabular*}{\tblwidth}{@{\extracolsep{\fill}}llrrr@{}}
\toprule
\textbf{Model} & \textbf{Fault} & \textbf{0.5\%} & \textbf{1\%} & \textbf{2\%} \\
\midrule
GPT-4o-mini      & HDF & 100.0 & 100.0 & 100.0 \\
                 & OSF &  33.4 &  43.6 &  50.8 \\
                 & PWF &   0.0 &   0.0 &   0.0 \\
\midrule
Gemini 2.5 Flash & HDF & 100.0 & 100.0 & 100.0 \\
                 & OSF &  98.8 &  99.7 &  99.8 \\
                 & PWF &  89.2 &  94.0 &  94.4 \\
\midrule
Llama 3.3 70B    & HDF & 100.0 & 100.0 & 100.0 \\
                 & OSF &  25.8 &  29.7 &  30.9 \\
                 & PWF &   2.1 &   3.4 &   4.7 \\
\bottomrule
\end{tabular*}
\end{table}
\newpage
\section{Confidence Calibration}
\label{app:confidence}
\begin{table}[width=.9\linewidth,cols=5,pos=h]
\caption{Mean self-reported confidence for responses with correct vs.\ incorrect S3 computation, with Mann--Whitney $U$ test. Because the three runs per sample share identical inputs, these comparisons are exploratory. HDF is computed correctly by both models in all conditions; PWF is never computed correctly by GPT-4o-mini. A dash indicates all responses fell into one group or that one group was too small for a meaningful test.}
\label{tab:confidence}
\begin{tabular*}{\tblwidth}{@{\extracolsep{\fill}}llrrr@{}}
\toprule
\textbf{Model / Cond.}
  & \textbf{Fault}
  & \textbf{Correct}
  & \textbf{Wrong}
  & \textbf{$p$} \\
\midrule
GPT-4o-mini B & HDF & 90.9 & ---  & ---  \\
              & PWF & ---  & 91.0 & ---  \\
              & OSF & 90.7 & 91.2 & .093 \\
\addlinespace
GPT-4o-mini C & HDF & 87.4 & ---  & ---  \\
              & PWF & ---  & 87.5 & ---  \\
              & OSF & 87.6 & 87.2 & .235 \\
\addlinespace
GPT-4o-mini D & HDF & 50.4 & ---  & ---  \\
              & PWF & ---  & 50.5 & ---  \\
              & OSF & 48.1 & 54.0 & .002 \\
\midrule
Gemini B      & HDF & 99.9 & ---   & ---  \\
              & PWF & 99.9 & 100.0 & .036 \\
              & OSF & 99.9 & 100.0 & .669 \\
\addlinespace
Gemini C      & HDF & 98.0 & ---  & ---  \\
              & PWF & 97.9 & 99.4 & ${<}.001$ \\
              & OSF & 98.0 & 96.2 & ---  \\
\addlinespace
Gemini D      & HDF & 92.7 & ---  & ---  \\
              & PWF & 92.4 & 95.7 & .005 \\
              & OSF & 92.7 & 92.5 & ---  \\
\bottomrule
\end{tabular*}
\end{table}

\newpage

\section{S3 Accuracy by Sample Class}
\label{app:split}

Table~\ref{tab:split_s3} reports condition B S3 accuracy separately for
failure and no-failure samples. Differences are at most 2.9 percentage
points except for GPT-4o-mini on OSF. The HDF $>$ OSF $>$ PWF gradient and cross-model ordering hold within both subsets.

\begin{table}[width=.9\linewidth,cols=5,pos=h]
\caption{S3 computation accuracy (\%) by sample class (condition B). Failure = Machine failure $= 1$ ($n = 339$); No-failure = Machine failure $= 0$ ($n = 339$). Computed over individual responses (three runs per sample).}
\label{tab:split_s3}
\begin{tabular*}{\tblwidth}{@{\extracolsep{\fill}}llrrr@{}}
\toprule
\textbf{Model} & \textbf{Fault} & \textbf{Failure} & \textbf{No-failure} & \textbf{Diff} \\
\midrule
GPT-4o-mini      & HDF & 100.0 & 100.0 &  0.0 \\
                 & OSF &  44.3 &  57.3 & 13.0 \\
                 & PWF &   0.0 &   0.0 &  0.0 \\
\midrule
Gemini 2.5 Flash & HDF & 100.0 & 100.0 &  0.0 \\
                 & OSF &  99.6 &  99.9 &  0.3 \\
                 & PWF &  93.0 &  95.9 &  2.9 \\
\midrule
Llama 3.3 70B    & HDF & 100.0 & 100.0 &  0.0 \\
                 & OSF &  29.6 &  32.2 &  2.6 \\
                 & PWF &   4.4 &   4.9 &  0.5 \\
\bottomrule
\end{tabular*}
\end{table}

\section{API parameters}
\label{app:api_param}
\begin{table}[width=.9\linewidth,cols=5,pos=h]
\caption{API configuration for each model.}
\label{tab:api_config}
\begin{tabular*}{\tblwidth}{@{\extracolsep{\fill}}lrrrr@{}}
\toprule
\textbf{Parameter}
  & \textbf{GPT-4o-mini}
  & \textbf{Gemini 2.5 Flash}
  & \textbf{Llama 3.3 70B}
  & \textbf{GPT-5.6 Luna} \\
\midrule
Provider        & OpenAI        & Google AI         & OpenRouter        & OpenAI \\
Model string    & gpt-4o-mini   & gemini-2.5-flash  & \shortstack{meta-llama/\\llama-3.3-70b-instruct} & gpt-5.6-luna \\
Temperature     & 0             & 0                 & 0                 & 1 (API-fixed) \\
Reasoning effort & N/A          & none               & N/A               & none \\
Max tokens      & 1000          & 1000              & 1000              & 2000 (completion) \\
Thinking        & N/A           & Disabled          & N/A               & Disabled \\
JSON enforce    & Prompt-only   & Prompt-only       & Prompt-only       & Prompt-only \\
Runs / sample   & 3             & 3                 & 3                 & 3 \\
\bottomrule
\end{tabular*}
\end{table}
\newpage
\section{API Counts}
\label{app:api_count}
\begin{table}[width=.9\linewidth,cols=6,pos=h]
\caption{Data accounting: API calls per model and condition.}
\label{tab:data_accounting}
\begin{tabular*}{\tblwidth}{@{\extracolsep{\fill}}llrrrr@{}}
\toprule
\textbf{Model} & \textbf{Condition} & \textbf{Expected} & \textbf{Received} & \textbf{Parse Fail} & \textbf{Valid} \\
\midrule
Gemini      & A & 2034 & 2033 & 0  & 2033 \\
            & B & 2034 & 2034 & 0  & 2034 \\
            & C & 2034 & 2034 & 4  & 2030 \\
            & D & 2034 & 2034 & 11 & 2023 \\
\midrule
GPT-4o-mini & A & 2034 & 2034 & 0  & 2034 \\
            & B & 2034 & 2034 & 1  & 2033 \\
            & C & 2034 & 2034 & 1  & 2033 \\
            & D & 2034 & 2034 & 0  & 2034 \\
\midrule
Llama       & B & 2034 & 2034 & 3  & 2031 \\
\midrule
GPT-5.6 Luna & B & 2034 & 2034 & 5  & 2029 \\
\bottomrule
\end{tabular*}
\end{table}

\end{document}